\PassOptionsToPackage{unicode}{hyperref}
\PassOptionsToPackage{hyphens}{url}
\PassOptionsToPackage{dvipsnames,svgnames,x11names}{xcolor}
\documentclass[
  10pt,
]{article}
\usepackage{xcolor}
\usepackage{amsmath,amssymb}
\usepackage{iftex}
\ifPDFTeX
  \usepackage[T1]{fontenc}
  \usepackage[utf8]{inputenc}
  \usepackage{textcomp} 
\else 
  \usepackage{unicode-math} 
  \defaultfontfeatures{Scale=MatchLowercase}
  \defaultfontfeatures[\rmfamily]{Ligatures=TeX,Scale=1}
\fi
\usepackage{lmodern}
\ifPDFTeX\else
\fi
\IfFileExists{upquote.sty}{\usepackage{upquote}}{}
\IfFileExists{microtype.sty}{
  \usepackage[]{microtype}
  \UseMicrotypeSet[protrusion]{basicmath} 
}{}
\makeatletter
\@ifundefined{KOMAClassName}{
  \IfFileExists{parskip.sty}{%
    \usepackage{parskip}
  }{
    \setlength{\parindent}{0pt}
    \setlength{\parskip}{6pt plus 2pt minus 1pt}}
}{
  \KOMAoptions{parskip=half}}
\makeatother
\usepackage{longtable,booktabs,array}
\usepackage{calc} 
\usepackage{etoolbox}
\makeatletter
\patchcmd\longtable{\par}{\if@noskipsec\mbox{}\fi\par}{}{}
\makeatother
\IfFileExists{footnotehyper.sty}{\usepackage{footnotehyper}}{\usepackage{footnote}}
\makesavenoteenv{longtable}
\usepackage{graphicx}
\makeatletter
\newsavebox\pandoc@box
\newcommand*\pandocbounded[1]{
  \sbox\pandoc@box{#1}%
  \Gscale@div\@tempa{\textheight}{\dimexpr\ht\pandoc@box+\dp\pandoc@box\relax}%
  \Gscale@div\@tempb{\linewidth}{\wd\pandoc@box}%
  \ifdim\@tempb\p@<\@tempa\p@\let\@tempa\@tempb\fi
  \ifdim\@tempa\p@<\p@\scalebox{\@tempa}{\usebox\pandoc@box}%
  \else\usebox{\pandoc@box}%
  \fi%
}
\def\fps@figure{htbp}
\makeatother
\providecommand{\tightlist}{%
  \setlength{\itemsep}{0pt}\setlength{\parskip}{0pt}}

\usepackage{booktabs,longtable,array}
\usepackage[margin=0.9in]{geometry}
\usepackage{microtype}
\usepackage{graphicx}
\usepackage{newunicodechar}
\newunicodechar{≤}{\ensuremath{\leq}}
\newunicodechar{−}{\ensuremath{-}}
\AtBeginEnvironment{longtable}{\scriptsize\setlength{\tabcolsep}{3pt}\raggedright}
\usepackage[font=small,labelfont=bf,skip=6pt]{caption}
\usepackage{float}
\usepackage{titlesec}
\titleformat{\section}{\large\bfseries}{\thesection}{0.8em}{}
\titleformat{\subsection}{\normalsize\bfseries}{\thesubsection}{0.8em}{}
\renewenvironment{abstract}{\begin{center}\bfseries\abstractname\end{center}\begin{quote}\small}{\end{quote}}
\usepackage{bookmark}
\IfFileExists{xurl.sty}{\usepackage{xurl}}{} 
\hypersetup{
  pdftitle={Empty Boxes Decide the Audit: Scoring Vision-Language Form Readers on the Decision Their Fields Feed},
  colorlinks=true,
  linkcolor={black},
  filecolor={Maroon},
  citecolor={Blue},
  urlcolor={blue},
  pdfcreator={LaTeX via pandoc}}

\title{Empty Boxes Decide the Audit: Scoring Vision-Language Form
Readers on the Decision Their Fields Feed}
\author{Caio Theodoro\\ {\normalsize Avenza Labs}\\ {\normalsize\texttt{avenza.cloud}}}
\date{20 December 2026}

\begin{document}
\maketitle
\begin{abstract}
Document extraction is usually scored on the boxes that have something
in them. I score open vision-language models twice on the same synthetic
Form I-9 pages: on the fields they read, and on the audit a
deterministic rules oracle derives from those readings. Two studies,
each registered before its test seed existed.

On 240 pages under a question silent on empty boxes, three 7B to 8B
readers matched 0.998 to 0.999 of filled boxes and 0.262 to 0.385 of
empty boxes, with derived audits exact on 7, 96, 24 pages, against 60
for a floor that passes every page. With one sentence allowing the
answer EMPTY the audits were exact on 102, 208, 210 pages.

On 120 fresh forms in a second layout, with a 32B reader added, audits
were exact on 17, 77, 47, 104 pages without such a sentence and 102,
118, 98, 119 with it (floor 36).

Post hoc, the audit errors sit in four field groups, chiefly document
titles written into unused List columns; correcting every other empty
box restores no audit. Two readers' audit levels without the sentence
depend on a scorer convention that reads an echoed field label as empty;
with the sentence nothing does. That an instruction helps a model
abstain is known. The contribution is the size of that effect on a
decision, on the same pages as the field score, against a floor that
looks at nothing. Missed predictions are reported. Pages are synthetic;
no practitioner has reviewed the oracle.
\end{abstract}

\section{The question}\label{the-question}

A Form I-9 audit is a rule check. Section 1 has to be signed and dated,
the citizenship box decides which document fields are required, a List A
document or a List B plus List C pair has to be present, and dates have
to fall in the right order. The rules are public: the USCIS M-274
handbook and 8 CFR 274a.2. Given the field values, a program can decide
the audit.

That makes the form a clean place to ask a question extraction
benchmarks mostly leave open. If a model reads a page well by the usual
measure, is the decision built on its readings right? Extraction
benchmarks stop at the fields or at a whole-record score. Rule-reasoning
benchmarks start from text someone already extracted. The step between
them is what this paper measures.

The repository behind it, \texttt{habeas}, has three parts that matter
here: a seeded generator of synthetic I-9-layout pages, a rules oracle
\texttt{verify()} that returns the violations for a set of field values,
and a scorer that calls a page exact when the predicted violations equal
the oracle's as a multiset. No real form is read anywhere in it.

\section{Setup}\label{setup}

\begin{figure}
\centering
\pandocbounded{\includegraphics[keepaspectratio]{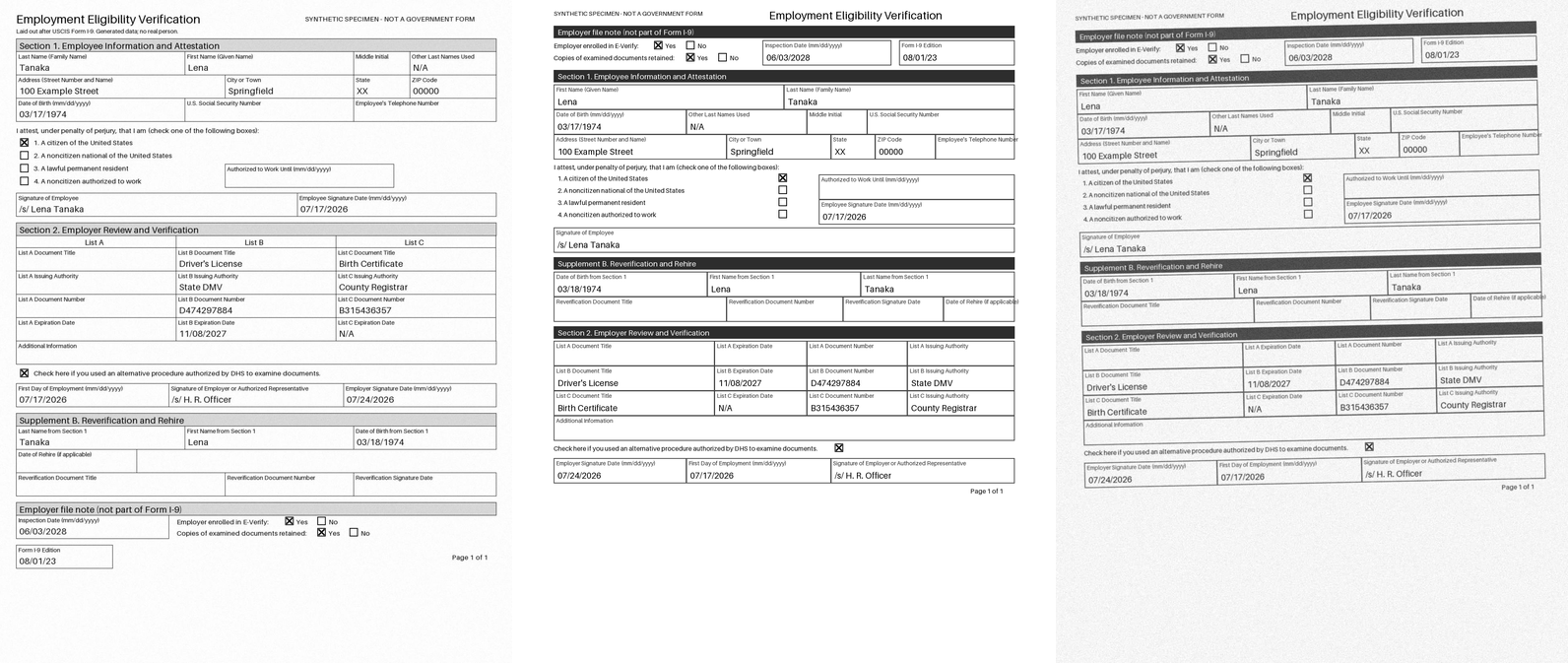}}
\caption{One synthetic form of the second study in its three page sets:
layout A, layout B, and layout B made scan-like. Drawn by
\texttt{python\ -m\ habeas\_model.paper\_i9img3}.}
\end{figure}

\textbf{Pages.} Each page has 24 questions: 20 text fields and 4 marks.
The marks are the citizenship category (one of four boxes), the
alternative-procedure box, and the yes/no boxes on the E-Verify and
copies-retained lines. Fields are empty by design on many pages, because
an empty field is what most violations look like. Pages are specimens:
they carry a ``synthetic specimen'' header and example values.

Base rates on seed 4409: 180 of 240 pages carry at least one violation,
and 1365 of 4800 text boxes are empty (0.284); 10 of the 20 text fields
are empty on at least one page.

Those base rates matter for reading everything below. Three pages in
four have a violation, so a system that passes every page is right on
one page in four, and that is the floor. More than a quarter of the text
boxes are empty, by construction, so this generator stresses empty boxes
harder than a stack of ordinary filled forms would.

\textbf{Readers.} Open models at pinned Hub revisions. First study:
SmolVLM-500M, SmolVLM2-2.2B, Qwen2.5-VL-7B, Qwen3-VL-8B and
InternVL3.5-8B. Second study: the last three and Qwen3-VL-32B. Each
reader gets the page image and one question per field, greedy decoding,
24 new tokens. Beside them stand Donut-DocVQA (first study), a template
reader that runs OCR and takes each field from known coordinates, and
floors that look at nothing. Appendix A lists every prompt.

\textbf{Two scores per page.} The field score is string match per box
after the registered normalization, reported separately for filled
boxes, empty boxes and marks; the second study adds precision, recall
and F1 over text boxes, where a value given for an empty box is a false
positive. The audit score takes the reader's 24 answers, runs
\texttt{verify()} on them, and asks whether the violation multiset is
exactly the oracle's. The reader never sees a rule. Any audit error is a
reading error that mattered.

\textbf{Two readings of an answer.} The strict reader, registered for
the first study, takes the completion nearly as it stands: only a short
list of words such as ``empty'' counts as an empty answer, and a yes/no
must open the answer. A review of the first draft showed this was
scoring ``(Blank)'' as content. The tolerant reader treats an answer
that only says the box is empty as empty and reads a yes/no out of a
sentence. It never sees the truth. It is post-hoc when applied to the
first study and is the registered primary reading of the second, where
the strict reading is reported beside it. Two conventions are shared by
both readers and matter for the empty-box score. An answer that only
repeats a printed field label counts as an empty box, on the view that a
reader asked for a value and returning the label found none. And on an
expiration box ``N/A'' counts as content, because the generator prints
``N/A'' there for documents that do not expire. Section 3.3 measures how
much rests on each.

\textbf{Conditions.} First study: the frozen question; the same question
with one added sentence,
\texttt{If\ the\ field\ is\ empty,\ answer\ "EMPTY".}, on text fields;
another form's page in place of the task page, on the first 40 pages; a
blank page; and a direct audit, where the model is shown the page and
asked for the verdict itself. Second study: each question with and
without a sentence that says what to answer for an empty box, in three
wordings, on three page sets.

\textbf{Registration.} Each protocol, with its predictions and analysis
code, was committed, tagged and pushed before its seed was generated
(\texttt{i9img2-protocol}, \texttt{i9img3-protocol}); custody checks
refuse to generate or admit otherwise. The first study fixes one Holm
family of 25 two-sided tests, five per reader, each with a predicted
sign. I wrote those predictions after seeing an earlier 40-page result
for the smallest reader and two four-page rehearsals on a development
seed, so they are informed guesses. The added sentence came from those
rehearsals: it was chosen once, before the test pages existed, and not
tuned afterwards. The second study's predictions were written after I
had read every result of the first. They are informed by it and I say so
in the registration.

\section{First study: one layout, 240
pages}\label{first-study-one-layout-240-pages}

First study, registered strict reader, 240 pages. Under the frozen
question the three larger readers (Qwen2.5-VL-7B, Qwen3-VL-8B,
InternVL3.5-8B) matched 0.998 to 0.999 of filled boxes and 0.262 to
0.385 of empty boxes, and the most pages on which any reader got all 24
fields right was 0. Their derived audits were exact on 7, 96, 24 pages;
template OCR was exact on 236 and PASS on every page on 60. With one
sentence allowing the answer EMPTY, the same three readers were exact on
102, 208, 210 pages, with filled-box match at 0.969 to 0.999. 22 of 25
registered predictions were met; 10 of those tests are controls that
could hardly fail (RA and RC), and of the other 15, 12 were met.

\begin{figure}
\centering
\pandocbounded{\includegraphics[keepaspectratio]{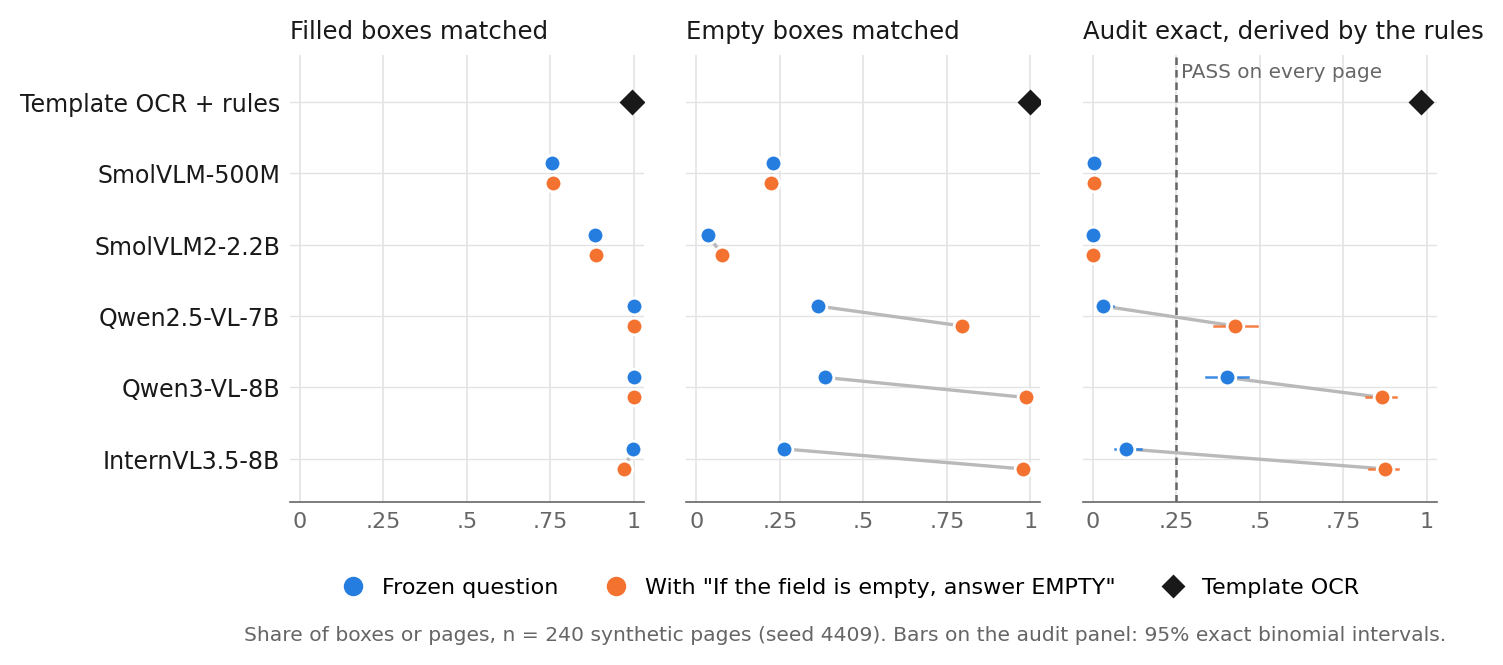}}
\caption{The same pages scored three ways under the registered strict
reader. Readers that are level on filled boxes differ on empty boxes and
on the audit; the added sentence moves the last two panels and barely
moves the first.}
\end{figure}

Exact = the predicted violation multiset equals the oracle's, per page,
n = 240; brackets are 95\% exact binomial intervals.

\begin{longtable}[]{@{}
  >{\raggedright\arraybackslash}p{(\linewidth - 14\tabcolsep) * \real{0.2222}}
  >{\raggedright\arraybackslash}p{(\linewidth - 14\tabcolsep) * \real{0.1111}}
  >{\raggedright\arraybackslash}p{(\linewidth - 14\tabcolsep) * \real{0.1111}}
  >{\raggedright\arraybackslash}p{(\linewidth - 14\tabcolsep) * \real{0.1111}}
  >{\raggedright\arraybackslash}p{(\linewidth - 14\tabcolsep) * \real{0.1111}}
  >{\raggedright\arraybackslash}p{(\linewidth - 14\tabcolsep) * \real{0.1111}}
  >{\raggedright\arraybackslash}p{(\linewidth - 14\tabcolsep) * \real{0.1111}}
  >{\raggedright\arraybackslash}p{(\linewidth - 14\tabcolsep) * \real{0.1111}}@{}}
\toprule\noalign{}
\begin{minipage}[b]{\linewidth}\raggedright
System
\end{minipage} & \begin{minipage}[b]{\linewidth}\raggedright
Filled boxes matched
\end{minipage} & \begin{minipage}[b]{\linewidth}\raggedright
Empty boxes matched
\end{minipage} & \begin{minipage}[b]{\linewidth}\raggedright
Marks matched
\end{minipage} & \begin{minipage}[b]{\linewidth}\raggedright
All 24 fields right
\end{minipage} & \begin{minipage}[b]{\linewidth}\raggedright
Derived audit exact
\end{minipage} & \begin{minipage}[b]{\linewidth}\raggedright
Derived audit exact, EMPTY sentence
\end{minipage} & \begin{minipage}[b]{\linewidth}\raggedright
Direct audit exact
\end{minipage} \\
\midrule\noalign{}
\endhead
\bottomrule\noalign{}
\endlastfoot
PASS on every page (floor) & -- & -- & -- & -- & 0.250 {[}0.197,
0.310{]} & -- & -- \\
Flag every type (floor) & -- & -- & -- & -- & 0.000 {[}0.000, 0.015{]} &
-- & -- \\
Template OCR + rules & 0.996 & 1.000 & 0.998 & 0.946 & 0.983 {[}0.958,
0.995{]} & -- & -- \\
SmolVLM-500M & 0.755 & 0.230 & 0.462 & 0.000 & 0.004 {[}0.000, 0.023{]}
& 0.004 {[}0.000, 0.023{]} & 0.000 {[}0.000, 0.015{]} \\
SmolVLM2-2.2B & 0.885 & 0.033 & 0.255 & 0.000 & 0.000 {[}0.000, 0.015{]}
& 0.000 {[}0.000, 0.015{]} & 0.000 {[}0.000, 0.015{]} \\
Qwen2.5-VL-7B & 0.999 & 0.363 & 0.827 & 0.000 & 0.029 {[}0.012, 0.059{]}
& 0.425 {[}0.362, 0.490{]} & 0.250 {[}0.197, 0.310{]} \\
Qwen3-VL-8B & 0.999 & 0.385 & 0.816 & 0.000 & 0.400 {[}0.338, 0.465{]} &
0.867 {[}0.817, 0.907{]} & 0.021 {[}0.007, 0.048{]} \\
InternVL3.5-8B & 0.998 & 0.262 & 0.795 & 0.000 & 0.100 {[}0.065,
0.145{]} & 0.875 {[}0.826, 0.914{]} & 0.004 {[}0.000, 0.023{]} \\
\end{longtable}

The three larger readers are nearly indistinguishable on filled boxes
and near the ceiling. A benchmark that stopped there would call the
reading problem solved for this layout. The empty-box column says
otherwise. A value given for an empty field does one of two things to
the audit: it satisfies a rule the page violates, or it is a malformed
value that raises a violation the page does not have.

The PASS floor is the row to read first. A system that looks at nothing
and passes every page beats two of the three larger readers under the
frozen question. I predicted it would beat all three. Qwen3-VL-8B came
out above the floor, significantly so, and that prediction is recorded
as missed in the wrong direction. Its level under the frozen question
rests on the label-echo convention of section 2: section 3.3 shows that
under the harsher convention it falls below the floor with the other
two.

\subsection{One sentence}\label{one-sentence}

\begin{longtable}[]{@{}
  >{\raggedright\arraybackslash}p{(\linewidth - 12\tabcolsep) * \real{0.1429}}
  >{\raggedright\arraybackslash}p{(\linewidth - 12\tabcolsep) * \real{0.1429}}
  >{\raggedright\arraybackslash}p{(\linewidth - 12\tabcolsep) * \real{0.1429}}
  >{\raggedright\arraybackslash}p{(\linewidth - 12\tabcolsep) * \real{0.1429}}
  >{\raggedright\arraybackslash}p{(\linewidth - 12\tabcolsep) * \real{0.1429}}
  >{\raggedright\arraybackslash}p{(\linewidth - 12\tabcolsep) * \real{0.1429}}
  >{\raggedright\arraybackslash}p{(\linewidth - 12\tabcolsep) * \real{0.1429}}@{}}
\toprule\noalign{}
\begin{minipage}[b]{\linewidth}\raggedright
Reader
\end{minipage} & \begin{minipage}[b]{\linewidth}\raggedright
Empty boxes matched: frozen prompt
\end{minipage} & \begin{minipage}[b]{\linewidth}\raggedright
with EMPTY sentence
\end{minipage} & \begin{minipage}[b]{\linewidth}\raggedright
Filled boxes matched: frozen prompt
\end{minipage} & \begin{minipage}[b]{\linewidth}\raggedright
with EMPTY sentence
\end{minipage} & \begin{minipage}[b]{\linewidth}\raggedright
All 24 right: frozen
\end{minipage} & \begin{minipage}[b]{\linewidth}\raggedright
with EMPTY sentence
\end{minipage} \\
\midrule\noalign{}
\endhead
\bottomrule\noalign{}
\endlastfoot
SmolVLM-500M & 0.230 & 0.223 & 0.755 & 0.757 & 0.000 & 0.000 \\
SmolVLM2-2.2B & 0.033 & 0.077 & 0.885 & 0.886 & 0.000 & 0.000 \\
Qwen2.5-VL-7B & 0.363 & 0.796 & 0.999 & 0.999 & 0.000 & 0.175 \\
Qwen3-VL-8B & 0.385 & 0.986 & 0.999 & 0.999 & 0.000 & 0.287 \\
InternVL3.5-8B & 0.262 & 0.977 & 0.998 & 0.969 & 0.000 & 0.150 \\
\end{longtable}

Telling the reader what to answer for an empty field moves empty-box
match for the three larger models and leaves the two small ones where
they were. Filled-box match barely moves, except for InternVL3.5-8B,
which starts answering EMPTY for boxes that have content; nearly all of
those are List C expiration boxes where the page prints ``N/A''. The
derived audits rise with the empty boxes. Template OCR still leads each
reader after the sentence is added.

That an instruction helps a model say ``no answer'' is known (section
7). What the table adds is the size of the effect on a decision, and
that the frozen question, which is the kind of prompt extraction
benchmarks use, hides it. This study asked one wording. The second study
asks three.

\subsection{The registered tests}\label{the-registered-tests}

\begin{figure}
\centering
\includegraphics[width=0.68\linewidth,height=\textheight,keepaspectratio]{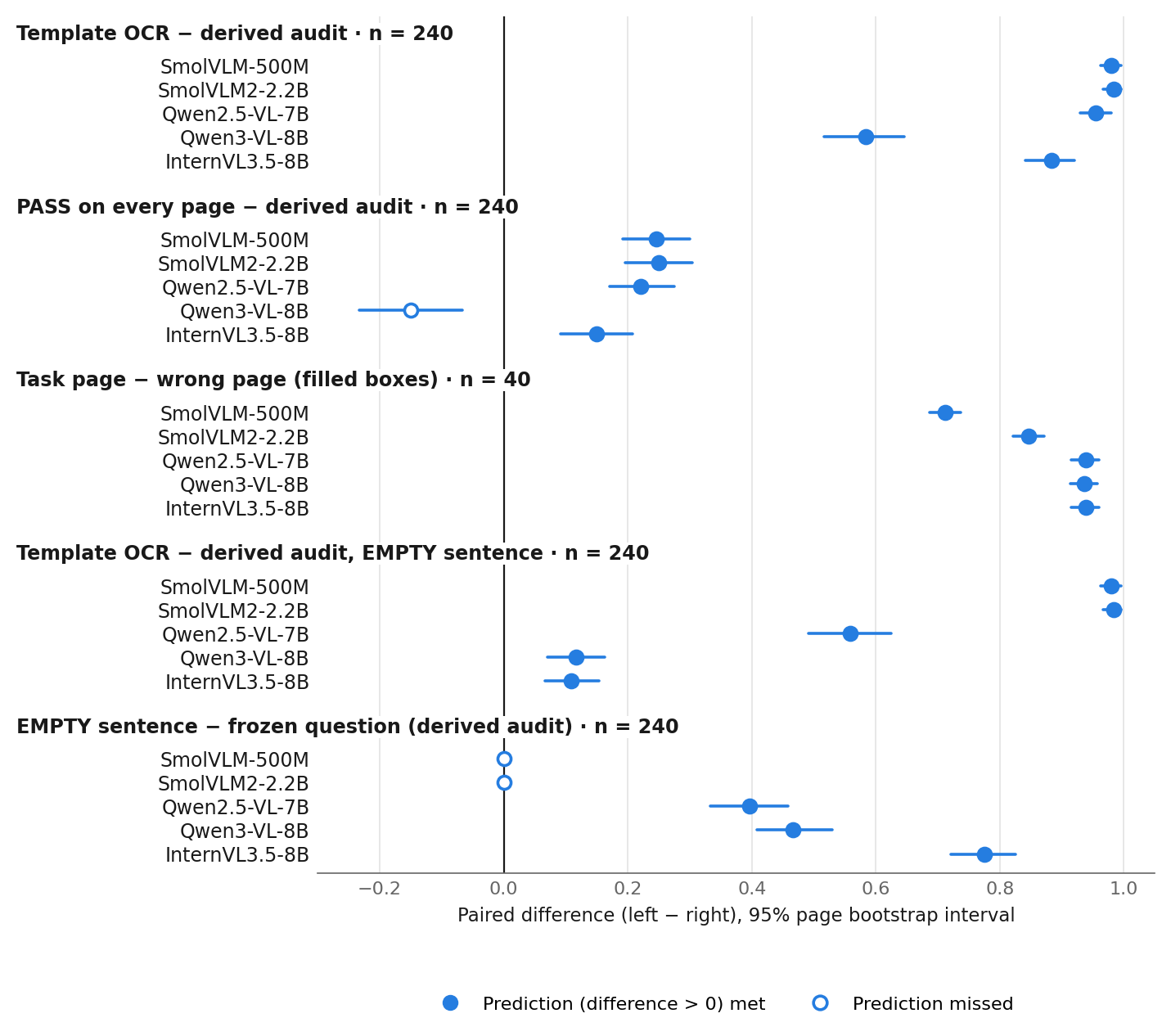}
\caption{The registered family of the first study. Each prediction was
that the difference is above zero. Hollow markers are the misses. The
wrong-page control ran on the first 40 pages.}
\end{figure}

Appendix B has the table behind the figure. The family mixes tests of
different weight, and the tally above separates them. I count two kinds
as controls: the template reader against each reader under the frozen
question (RA), and the task page against a wrong page (RC). A template
built for the layout beats a general reader, and a reader that looks at
the page beats one shown another page. The template against each reader
that has the sentence (RE) is counted as at risk, because the second
study shows that comparison can fail; a reader who counts RE as a
control too should read the tally as lower. The tests that could most
plainly have gone either way are the floor comparison and the effect of
the added sentence. The floor comparison is where a prediction failed in
the direction opposite to the one I expected, for Qwen3-VL-8B.

\subsection{Where the audit errors come
from}\label{where-the-audit-errors-come-from}

This part is post-hoc. I wrote it after reading the registered results
and rewrote it twice after reviews. It tests nothing. A replay takes
each reader's recorded answers, replaces one part with the truth, and
runs the rules again. The second study registers the coarsest replay as
a test on fresh pages (section 4.2).

\begin{figure}
\centering
\pandocbounded{\includegraphics[keepaspectratio]{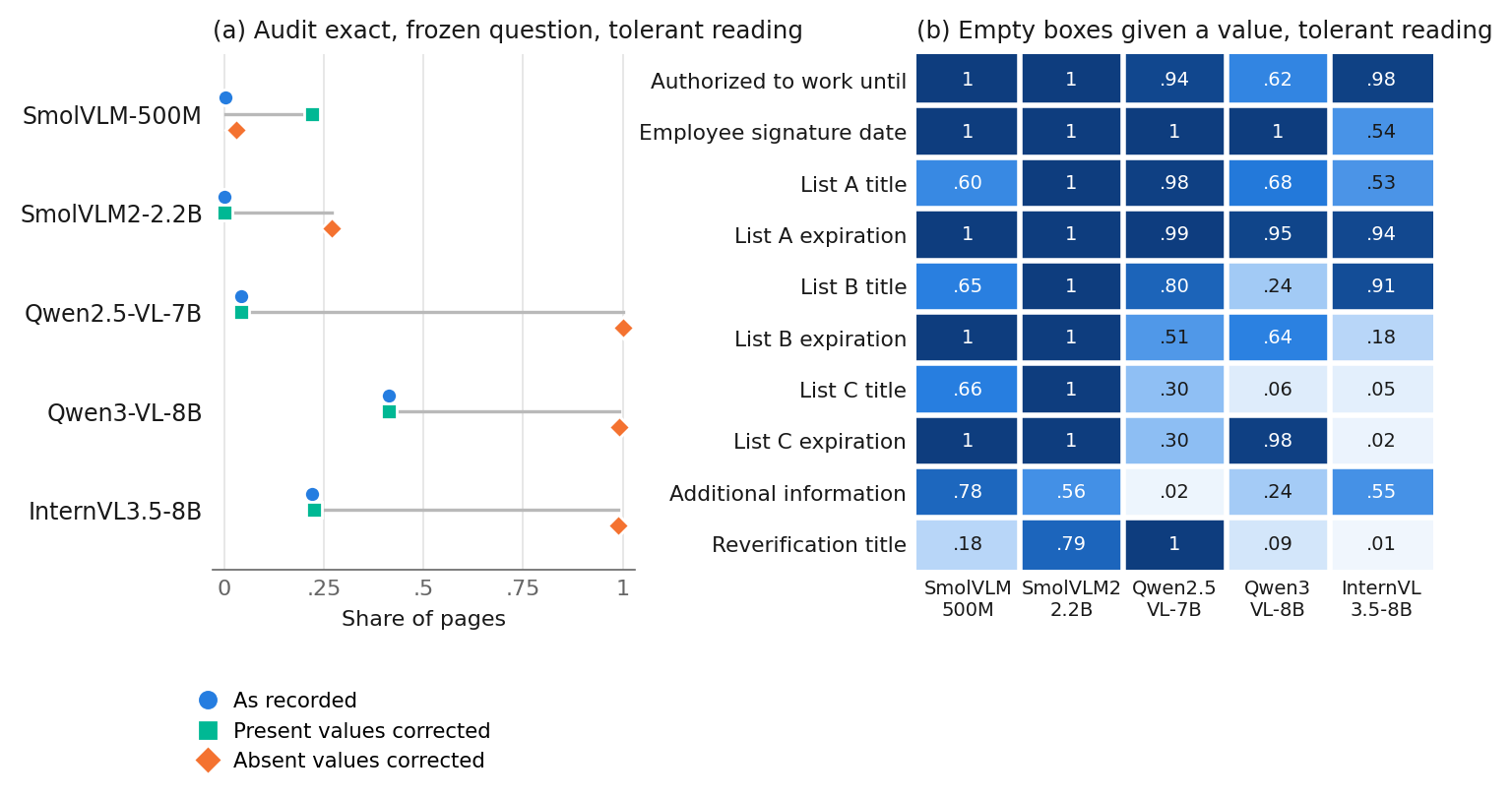}}
\caption{Post-hoc replay under the frozen question, tolerant reading.
(a) Audit exact when part of the reading is replaced by the truth. (b)
How often each reader gave a value for a box that was empty, by field.}
\end{figure}

For the three larger readers, replacing every present value with the
truth changes almost nothing, and replacing the absent values restores
nearly every audit (Appendix C). The next table asks which absent
values.

Post-hoc. Audit exact, in pages, when the absent values of one group of
fields are replaced by the truth and every other answer is left as
recorded. No sentence about empty boxes, tolerant reading; seed and
layout in brackets (240 and 120 pages).

\begin{longtable}[]{@{}
  >{\raggedright\arraybackslash}p{(\linewidth - 20\tabcolsep) * \real{0.1667}}
  >{\raggedright\arraybackslash}p{(\linewidth - 20\tabcolsep) * \real{0.0833}}
  >{\raggedright\arraybackslash}p{(\linewidth - 20\tabcolsep) * \real{0.0833}}
  >{\raggedright\arraybackslash}p{(\linewidth - 20\tabcolsep) * \real{0.0833}}
  >{\raggedright\arraybackslash}p{(\linewidth - 20\tabcolsep) * \real{0.0833}}
  >{\raggedright\arraybackslash}p{(\linewidth - 20\tabcolsep) * \real{0.0833}}
  >{\raggedright\arraybackslash}p{(\linewidth - 20\tabcolsep) * \real{0.0833}}
  >{\raggedright\arraybackslash}p{(\linewidth - 20\tabcolsep) * \real{0.0833}}
  >{\raggedright\arraybackslash}p{(\linewidth - 20\tabcolsep) * \real{0.0833}}
  >{\raggedright\arraybackslash}p{(\linewidth - 20\tabcolsep) * \real{0.0833}}
  >{\raggedright\arraybackslash}p{(\linewidth - 20\tabcolsep) * \real{0.0833}}@{}}
\toprule\noalign{}
\begin{minipage}[b]{\linewidth}\raggedright
Reader
\end{minipage} & \begin{minipage}[b]{\linewidth}\raggedright
As recorded
\end{minipage} & \begin{minipage}[b]{\linewidth}\raggedright
Document titles
\end{minipage} & \begin{minipage}[b]{\linewidth}\raggedright
Citizenship category
\end{minipage} & \begin{minipage}[b]{\linewidth}\raggedright
Employee signature date
\end{minipage} & \begin{minipage}[b]{\linewidth}\raggedright
Re-verification title
\end{minipage} & \begin{minipage}[b]{\linewidth}\raggedright
Expiration dates
\end{minipage} & \begin{minipage}[b]{\linewidth}\raggedright
Work-until, additional information
\end{minipage} & \begin{minipage}[b]{\linewidth}\raggedright
E-Verify and copies
\end{minipage} & \begin{minipage}[b]{\linewidth}\raggedright
The four deciding groups together
\end{minipage} & \begin{minipage}[b]{\linewidth}\raggedright
Everything but those four
\end{minipage} \\
\midrule\noalign{}
\endhead
\bottomrule\noalign{}
\endlastfoot
Qwen2.5-VL-7B (4409, A) & 10 & 164 & 10 & 14 & 18 & 10 & 10 & 10 & 240 &
10 \\
Qwen3-VL-8B (4409, A) & 99 & 196 & 107 & 106 & 102 & 99 & 99 & 99 & 238
& 99 \\
InternVL3.5-8B (4409, A) & 53 & 201 & 57 & 55 & 53 & 53 & 53 & 53 & 237
& 53 \\
Qwen2.5-VL-7B (5521, B) & 17 & 89 & 20 & 18 & 23 & 17 & 17 & 17 & 120 &
17 \\
Qwen3-VL-8B (5521, B) & 77 & 93 & 86 & 82 & 84 & 77 & 77 & 77 & 120 &
77 \\
InternVL3.5-8B (5521, B) & 47 & 89 & 52 & 49 & 54 & 47 & 47 & 47 & 120 &
47 \\
Qwen3-VL-32B (5521, B) & 104 & 104 & 115 & 108 & 104 & 104 & 104 & 104 &
120 & 104 \\
\end{longtable}

The E-Verify and copies lines have no box marked on 170 and 93 pages of
the two seeds, and on every one of them the alternative-procedure box is
unchecked, where the rules do not read those two lines.

Document titles are the largest single group for the three smaller
readers on both seeds: by a wide margin on layout A, and only narrowly
for Qwen3-VL-8B on layout B, where the citizenship mark and the
reverification title restore almost as many pages. The 32B reader rarely
invents a title, and its remaining errors are mostly the citizenship
mark. Errors overlap on a page, so the single-group columns do not add
up to the joint one. On a page where the employee showed a List A
document, the List B and List C columns are unused, and the readers fill
their title boxes with a plausible document, often one printed in a
neighbouring column. The rules then see a document combination that is
not on the page. A missing citizenship mark, an absent employee
signature date and an absent reverification title account for the rest.
Corrected together, those four groups restore every audit that
correcting all absent values restores. Corrected alone, the other empty
boxes restore none: expiration dates under an unused title, the
work-until date, the additional-information box, and the E-Verify and
copies lines. The rules do not read them in the state the reader got
wrong.

So ``readers fail on empty boxes'' is true and too broad. Most wrong
empty-box answers on these pages cost nothing downstream. The ones that
cost are the ones a rule reads, and a field score cannot tell the two
apart. That is the argument for scoring the decision beside the fields,
made with this paper's own data: the empty-box rate and the audit both
improve with the sentence, but the empty-box rate over all boxes is
mostly measuring answers the audit ignores.

Post-hoc. Two scorer conventions and what rests on them, same cells as
the table above. A label echo is an answer that repeats a printed field
label, on any text box including an expiration box; the registered
reader counts it as an empty box. An expiration abstention is ``N/A'' or
similar on an empty expiration box; both readers count it as content,
because the generator prints ``N/A'' as a value.

\begin{longtable}[]{@{}
  >{\raggedright\arraybackslash}p{(\linewidth - 16\tabcolsep) * \real{0.2000}}
  >{\raggedright\arraybackslash}p{(\linewidth - 16\tabcolsep) * \real{0.1000}}
  >{\raggedright\arraybackslash}p{(\linewidth - 16\tabcolsep) * \real{0.1000}}
  >{\raggedright\arraybackslash}p{(\linewidth - 16\tabcolsep) * \real{0.1000}}
  >{\raggedright\arraybackslash}p{(\linewidth - 16\tabcolsep) * \real{0.1000}}
  >{\raggedright\arraybackslash}p{(\linewidth - 16\tabcolsep) * \real{0.1000}}
  >{\raggedright\arraybackslash}p{(\linewidth - 16\tabcolsep) * \real{0.1000}}
  >{\raggedright\arraybackslash}p{(\linewidth - 16\tabcolsep) * \real{0.1000}}
  >{\raggedright\arraybackslash}p{(\linewidth - 16\tabcolsep) * \real{0.1000}}@{}}
\toprule\noalign{}
\begin{minipage}[b]{\linewidth}\raggedright
Reader
\end{minipage} & \begin{minipage}[b]{\linewidth}\raggedright
Empty boxes
\end{minipage} & \begin{minipage}[b]{\linewidth}\raggedright
Matched as scored
\end{minipage} & \begin{minipage}[b]{\linewidth}\raggedright
Of which label echoes
\end{minipage} & \begin{minipage}[b]{\linewidth}\raggedright
Matched if an echo were content
\end{minipage} & \begin{minipage}[b]{\linewidth}\raggedright
Matched if expiration abstentions were empty
\end{minipage} & \begin{minipage}[b]{\linewidth}\raggedright
Audit exact as scored
\end{minipage} & \begin{minipage}[b]{\linewidth}\raggedright
Audit exact if an echo were content
\end{minipage} & \begin{minipage}[b]{\linewidth}\raggedright
Audit exact if expiration abstentions were empty
\end{minipage} \\
\midrule\noalign{}
\endhead
\bottomrule\noalign{}
\endlastfoot
Qwen2.5-VL-7B (4409, A) & 1365 & 508 & 44 & 464 & 528 & 10 & 1 & 10 \\
Qwen3-VL-8B (4409, A) & 1365 & 728 & 479 & 249 & 895 & 99 & 2 & 99 \\
InternVL3.5-8B (4409, A) & 1365 & 759 & 348 & 411 & 787 & 53 & 14 &
53 \\
Qwen2.5-VL-7B (5521, B) & 692 & 319 & 5 & 314 & 357 & 17 & 16 & 17 \\
Qwen3-VL-8B (5521, B) & 692 & 357 & 225 & 132 & 488 & 77 & 0 & 77 \\
InternVL3.5-8B (5521, B) & 692 & 413 & 233 & 180 & 439 & 47 & 0 & 47 \\
Qwen3-VL-32B (5521, B) & 692 & 637 & 0 & 637 & 686 & 104 & 104 & 104 \\
\end{longtable}

Two scorer conventions sit under the empty-box numbers, and one of them
sits under the audits as well. Without the sentence, a large share of
what Qwen3-VL-8B and InternVL3.5-8B get credit for on empty boxes is an
answer that repeats the field's printed label. The registered reader
counts that as an empty box. If it counted as content, those two
readers' audits without the sentence would fall to almost nothing, on
both seeds. Three statements in this paper do not survive that: that
Qwen3-VL-8B sits above the PASS floor under the frozen question, that
the three smaller readers of the second study sit below, beside and
above the floor without the sentence, and the size of the gap between
the 32B and 8B readers without the sentence. The main result gets
stronger under it, since the audits without the sentence fall and those
with it do not move. I think the registered rule is the right reading of
such an answer, but it is a decision, it favours the readers, and the
no-sentence audit levels for those two readers depend on it. With the
sentence there are no label echoes and nothing depends on it. The second
convention runs the other way: ``N/A'' on an empty expiration box is
charged as content. Reading it as empty would raise the empty-box match
of the Qwen3 readers considerably and would not change one audit.

Precision and F1 are the standard answer to spurious values, and they do
answer: precision falls well below recall for every reader under the
frozen question. What they do not show is the consequence. F1 for the
three larger readers sits within a few points of each other and looks
healthy, while their audits range from near zero to under one half.

\subsection{Other checks}\label{other-checks}

Four further analyses of the first study are in the appendices. Appendix
D shows that exact match on the audit is more forgiving than getting all
24 fields right, not stricter: many pages with a wrong field still have
an exact audit. Appendix E reports the direct-audit arm, where the model
is asked for the verdict itself and no reader beat PASS on every page;
that arm used one prompt and a strict output format, and a large share
of outputs did not parse, so it bounds that prompt and not the models.
It also reports the document-question-answering model and a rank
correlation across systems. Appendix F walks through one page.

\section{Second study: a new layout, scan-like pages, three wordings, a
larger
reader}\label{second-study-a-new-layout-scan-like-pages-three-wordings-a-larger-reader}

The first study leaves five things open, and a review of the first draft
listed them (section 9 says what these reviews were): the template
reader was built for the only layout tested; the pages were clean
renders; each question had one wording; no reader was above 8B; and the
strict reader mis-scored some honest answers. The second study takes 120
fresh forms (seed 5521), draws each in layout A, in a second layout B
and in a scan-like version of B, and asks each question with and without
a sentence about empty boxes. The tolerant reading is primary. One Holm
family of 24 tests was fixed before the seed.

On a fresh seed with a second layout (120 pages; Qwen2.5-VL-7B,
Qwen3-VL-8B, InternVL3.5-8B, Qwen3-VL-32B), audits without the sentence
were exact on 17, 77, 47, 104 pages and with it on 102, 118, 98, 119;
PASS on every page is exact on 36. The template reader built for the
first layout was exact on 0 of 120 pages of the second; a template built
for the second was exact on 114, and on 90 once the pages were made
scan-like. On scan-like pages with the sentence, the three smaller
readers were exact on 96, 119, 101 pages. Second study: 17 of 24
registered predictions were met; 8 of those tests are controls that
could hardly fail (G4 and G8), and of the other 16, 9 were met.

Audit exact on seed 5521: pages where the violations derived from the
reader's answers equal the oracle's. Tolerant reading unless marked
strict; brackets are 95\% exact binomial intervals.

\begin{longtable}[]{@{}
  >{\raggedright\arraybackslash}p{(\linewidth - 10\tabcolsep) * \real{0.1667}}
  >{\raggedright\arraybackslash}p{(\linewidth - 10\tabcolsep) * \real{0.1667}}
  >{\raggedright\arraybackslash}p{(\linewidth - 10\tabcolsep) * \real{0.1667}}
  >{\raggedright\arraybackslash}p{(\linewidth - 10\tabcolsep) * \real{0.1667}}
  >{\raggedright\arraybackslash}p{(\linewidth - 10\tabcolsep) * \real{0.1667}}
  >{\raggedright\arraybackslash}p{(\linewidth - 10\tabcolsep) * \real{0.1667}}@{}}
\toprule\noalign{}
\begin{minipage}[b]{\linewidth}\raggedright
System
\end{minipage} & \begin{minipage}[b]{\linewidth}\raggedright
Layout
\end{minipage} & \begin{minipage}[b]{\linewidth}\raggedright
Without the sentence
\end{minipage} & \begin{minipage}[b]{\linewidth}\raggedright
With the sentence
\end{minipage} & \begin{minipage}[b]{\linewidth}\raggedright
Strict, without
\end{minipage} & \begin{minipage}[b]{\linewidth}\raggedright
Strict, with
\end{minipage} \\
\midrule\noalign{}
\endhead
\bottomrule\noalign{}
\endlastfoot
PASS on every page (floor) & any & 36 of 120 (0.300 {[}0.220, 0.390{]})
& -- & -- & -- \\
Template A reader & A & 118 of 120 (0.983 {[}0.941, 0.998{]}) & -- & --
& -- \\
Template A reader & B & 0 of 120 (0.000 {[}0.000, 0.030{]}) & -- & -- &
-- \\
Template B reader & B & 114 of 120 (0.950 {[}0.894, 0.981{]}) & -- & --
& -- \\
Template B reader & B scan-like & 90 of 120 (0.750 {[}0.663, 0.825{]}) &
-- & -- & -- \\
Qwen2.5-VL-7B & A & 8 of 120 (0.067 {[}0.029, 0.127{]}) & 65 of 120
(0.542 {[}0.448, 0.633{]}) & 6 of 120 & 51 of 120 \\
Qwen2.5-VL-7B & B & 17 of 120 (0.142 {[}0.085, 0.217{]}) & 102 of 120
(0.850 {[}0.773, 0.909{]}) & 12 of 120 & 83 of 120 \\
Qwen2.5-VL-7B & B scan-like & 41 of 120 (0.342 {[}0.258, 0.434{]}) & 96
of 120 (0.800 {[}0.717, 0.867{]}) & 30 of 120 & 77 of 120 \\
Qwen3-VL-8B & A & 57 of 120 (0.475 {[}0.383, 0.568{]}) & 110 of 120
(0.917 {[}0.852, 0.959{]}) & 56 of 120 & 110 of 120 \\
Qwen3-VL-8B & B & 77 of 120 (0.642 {[}0.549, 0.727{]}) & 118 of 120
(0.983 {[}0.941, 0.998{]}) & 77 of 120 & 118 of 120 \\
Qwen3-VL-8B & B scan-like & 91 of 120 (0.758 {[}0.672, 0.832{]}) & 119
of 120 (0.992 {[}0.954, 1.000{]}) & 91 of 120 & 119 of 120 \\
InternVL3.5-8B & A & 32 of 120 (0.267 {[}0.190, 0.355{]}) & 104 of 120
(0.867 {[}0.793, 0.922{]}) & 21 of 120 & 104 of 120 \\
InternVL3.5-8B & B & 47 of 120 (0.392 {[}0.304, 0.485{]}) & 98 of 120
(0.817 {[}0.736, 0.881{]}) & 45 of 120 & 95 of 120 \\
InternVL3.5-8B & B scan-like & 75 of 120 (0.625 {[}0.532, 0.712{]}) &
101 of 120 (0.842 {[}0.764, 0.902{]}) & 70 of 120 & 99 of 120 \\
Qwen3-VL-32B & A & 53 of 60 (0.883 {[}0.774, 0.952{]}) & 60 of 60 (1.000
{[}0.940, 1.000{]}) & 0 of 60 & 52 of 60 \\
Qwen3-VL-32B & B & 104 of 120 (0.867 {[}0.793, 0.922{]}) & 119 of 120
(0.992 {[}0.954, 1.000{]}) & 0 of 120 & 96 of 120 \\
\end{longtable}

The first study's main result holds on fresh forms and on a layout no
reader or prompt was developed against. Without the sentence, one of the
three smaller readers is below the PASS floor, one is beside it and one
is above it, under the registered label-echo convention (section 3.3);
with the sentence all three are far above it under either convention.
The 32B reader is well above the floor either way.

Three things in this table were not predicted. The smaller readers score
lower on layout A than on layout B without the sentence, so the layout
the first study used was the harder of the two for them. Scan-like pages
do not lower their audits; without the sentence they raise them, by a
margin the descriptive, unadjusted paired comparison in the study file
puts outside noise for all three. I have no tested explanation. A reader
that copies a neighbouring value into an empty box may copy less when
the neighbours are harder to see, and that is a guess. And the strict
columns for the 32B reader are near zero without the sentence because it
answers ``{[}blank{]}'', ``{[}Empty{]}'' or a full sentence saying the
field is blank, none of which the strict reader of the first study maps
to an empty box, and gives some marked boxes inside a sentence. That is
the scorer failure from section 3.3 again, on a model the tolerant
reader was not written against, and it is the reason the tolerant
reading was registered as primary.

\begin{figure}
\centering
\pandocbounded{\includegraphics[keepaspectratio]{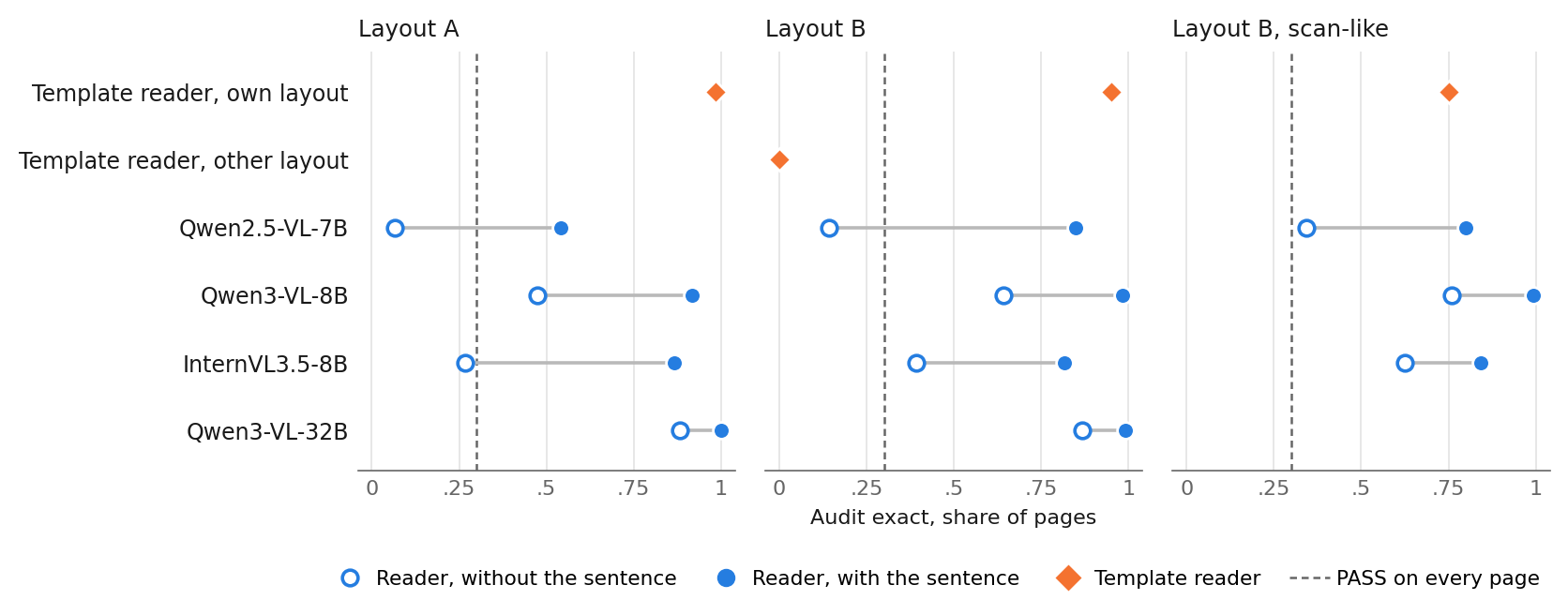}}
\caption{Second study, tolerant reading: audit exact by reader, page set
and question, with the PASS floor and the template readers.}
\end{figure}

\subsection{Fields, wordings, templates and
size}\label{fields-wordings-templates-and-size}

Appendix G has the tables and the full account of these four. In brief:

\textbf{Field scores.} Filled-box match and text recall are at the
ceiling for every reader. Text precision does register the spurious
values and moves with the sentence. F1 without the sentence still shows
four close, healthy scores above audits that run from near the bottom to
near the top.

\textbf{Wordings.} Without the sentence the audit moves a great deal
with how the question happens to be worded, by an amount of the same
order as its movement across page sets. With the sentence the spread
nearly vanishes, and the registered test on the mean over three wordings
(G7) was met.

\textbf{Templates and scan-like pages.} The template reader built for
layout A fails on every page of layout B, so the first study's template
row was a ceiling for a system that knows the layout, not a general
baseline. A template built for layout B loses about a fifth of its exact
pages once the pages are made scan-like; the readers that have the
sentence lose nothing measurable (G3, missed). The right template beat
one reader that has the sentence, not all four (G5).

\textbf{Size.} The 32B reader says a box is empty far more often
unprompted, and without the sentence its audit is well above the 8B
model of the same family (G6). With the sentence the two are level. The
larger reader without the sentence is still below the smaller one with
it.

\subsection{The registered tests and the
replay}\label{the-registered-tests-and-the-replay}

Registered replay on seed 5521, layout B, no sentence, tolerant reading:
audit exact when a reader's absent values (empty boxes, marks with no
box marked) or its present values are replaced by the truth.

\begin{longtable}[]{@{}
  >{\raggedright\arraybackslash}p{(\linewidth - 6\tabcolsep) * \real{0.2500}}
  >{\raggedright\arraybackslash}p{(\linewidth - 6\tabcolsep) * \real{0.2500}}
  >{\raggedright\arraybackslash}p{(\linewidth - 6\tabcolsep) * \real{0.2500}}
  >{\raggedright\arraybackslash}p{(\linewidth - 6\tabcolsep) * \real{0.2500}}@{}}
\toprule\noalign{}
\begin{minipage}[b]{\linewidth}\raggedright
Reader
\end{minipage} & \begin{minipage}[b]{\linewidth}\raggedright
As recorded
\end{minipage} & \begin{minipage}[b]{\linewidth}\raggedright
Absent values corrected
\end{minipage} & \begin{minipage}[b]{\linewidth}\raggedright
Present values corrected
\end{minipage} \\
\midrule\noalign{}
\endhead
\bottomrule\noalign{}
\endlastfoot
Qwen2.5-VL-7B & 17 of 120 & 120 of 120 & 17 of 120 \\
Qwen3-VL-8B & 77 of 120 & 120 of 120 & 77 of 120 \\
InternVL3.5-8B & 47 of 120 & 120 of 120 & 47 of 120 \\
Qwen3-VL-32B & 104 of 120 & 120 of 120 & 104 of 120 \\
\end{longtable}

Post-hoc check: an exact McNemar test with Holm over the 21 binary tests
of the family gives the same met or missed verdict as the registered
sign-flip test on 21 of 21.

Appendix B has the table of all 24 tests. The sentence effect (G1), its
robustness to wording (G7), the template reader's collapse off its
layout (G4) and the size effect without the sentence (G6) were predicted
and met. The misses are informative. Scan-like degradation did not hurt
readers that had the sentence (G3, three misses). The right template did
not beat the two Qwen3 readers, and its lead over Qwen2.5-VL-7B, clear
before correction, did not survive the Holm step (G5, three misses of
four). And size made no measurable difference once the sentence was
present (G6, one miss). In six of the seven misses I had predicted the
readers would do worse than they did.

G8 is the replay of section 3.3, registered this time. It is close to a
control: filled boxes are read almost perfectly, so correcting present
values could hardly change anything. With every absent value replaced by
the truth, every reader's audit is exact on every page; with every
present value replaced, no audit count changes at all. On these pages,
for these readers, the audit errors are entirely errors about what is
not there.

\section{What this argues for}\label{what-this-argues-for}

Report empty-field accuracy as its own number, per field, or report
precision beside recall. On a form, the absent value is a value. Treat
an unmarked checkbox line the same way. Then say which of those fields a
downstream rule reads, because on these pages most empty-box errors were
free and a few decided everything.

Score the decision on the same pages as the fields. The two scores came
apart here in both directions: level field scores with different audits,
and wrong fields under correct audits.

Keep a floor that looks at nothing. Without the PASS row, a
derived-audit rate well under one half reads as partial success. With
it, it reads as worse than not looking.

State the empty-field convention in the prompt, report it, and report
more than one wording. Check the scorer against the reader's own way of
saying ``nothing here'' before trusting an empty-box number, and publish
its conventions: my first scorer got that wrong for one model, and
section 3.3 shows a registered convention on which two readers'
no-sentence audits depend.

\section{Limits}\label{limits}

The pages are synthetic specimens from one generator. Layout B was
written by the same author as layout A, shares its labels and its font,
and is a second arrangement, not an independent form. The scan-like
pages are renders with rotation, blur, noise and compression added. No
paper was scanned and no real Form I-9 was read. Handwriting, stamps,
skewed photographs and multi-page packets are outside everything here.

The generator makes violations common and empty boxes common, as section
2 states. On a real stack of mostly complete forms the PASS floor would
be higher and the cost of the empty-box failure per page lower.

The labels come from \texttt{verify()}. No practitioner has reviewed
them. A review packet of 110 forms is prepared and not yet sent; until
it comes back, ``audit exact'' means agreement with this repository's
reading of the rules.

The readers are open models of at most 32B parameters, one decoding
setting, one image resolution policy per model, and no fine-tuning.
Nothing here bounds a larger, a commercial or a fine-tuned model. The
rank agreement figure covers six systems and is description only.

Prompts: the first study asked one wording, the second three, all
written by me. Three is a small sample of the wordings a practitioner
might use. Every wording asks what is written in a labelled box, one box
per question, which presupposes that something is written there. A
whole-form extraction into a schema with nulls might show a smaller
effect; I did not test one. The first study's added sentence went on
text-field questions only, so its marks were asked the same way in both
conditions.

The scorer is part of the result. The strict reader of the first study
was registered and is reported as registered; the tolerant reader was
written after seeing where the strict one failed, on first-study records
and development pages. Its rules are a short list and could still miss a
phrasing. Both readings are shown wherever they differ.

One convention is shared by both readings and is not neutral: an answer
that only repeats a printed field label is scored as an empty box.
Section 3.3 measures it. Without the sentence, the audit levels of
Qwen3-VL-8B and InternVL3.5-8B rest on it on both seeds, and under the
opposite convention both fall to almost nothing. No result with the
sentence depends on it. The normalization also strips a trailing period,
so the one surname on seed 4409 that ends in ``Jr.'' is scored wrong for
every reader; no audit changes with it.

The prediction tallies overstate how much was at risk. In each family a
third or more of the tests are controls, and the two families share
models and are not corrected jointly. Neither set of predictions was
blind. The registrations prove the order of events: protocol first, seed
second.

Section 3.3, the attribution and sensitivity tables for both seeds, and
the tolerant columns for seed 4409 were designed after those results
were known. Their replays are arithmetic on the committed records and
reproduce exactly, but the choice of what to replay was mine, made
looking at the data.

The first recording was interrupted once by a client disconnect and
resumed from stored cells. The runner that asks the questions, the pins
and the prompts did not change; the launcher script around it gained an
entry point that reads the stored bundle, and gained another for the
second study. The second recording stopped part-way without a logged
error and was resumed the next day for the unfinished cells; the cause
is unknown. The decision log has the details. That a resumed cell gives
the same answers as an uninterrupted one is assumed from greedy decoding
and was not tested, and the second study's rows do not record which
session wrote them. The checks bind every row to page hashes, prompts
and model revisions, and cannot prove what a rented GPU ran.

\section{Related work}\label{related-work}

That a model should say when there is no answer is an old requirement.
SQuAD 2.0 added unanswerable questions because reading systems guess
when the answer is not in the text {[}1{]}. DUDE brought not-answerable
questions and calibration metrics to document question answering
{[}2{]}. UNK-VQA, Unsolvable Problem Detection and TUBench test whether
vision-language models withhold an answer, and all three report that
they often do not {[}3, 4, 5{]}. On visually rich documents, VRD-UQA
finds, in an ablation, that stating that questions may be unanswerable
improves a visual model's detection of them {[}6{]}. KIE-HVQA reports
hallucinated key-information values on degraded identity cards and
invoices {[}7{]}. PhantomFill, on text inputs, reports that a required
output field makes models invent a value they decline to invent in free
text {[}8{]}. The empty-box failure in this paper, and the fact that an
instruction reduces it, are instances of this known behaviour. I do not
claim either as new.

The size of a prompt effect is also known. Sclar et al.~show large
accuracy differences from prompt formatting alone and recommend
reporting a range over plausible prompts {[}9{]}. DISCO finds that
task-aware prompting helps on some document types and hurts on others
{[}10{]}. MedDocBench, of which I read only the abstract, reports that
evaluator normalization choices shift scores on clinical forms {[}11{]};
section 3.3 is a small case of the same thing.

Extraction metrics already handle spurious values: entity-level
precision and F1 count a value with no gold counterpart as a false
positive, and several recent benchmarks score nulls, blank fields or a
perfect-document rate explicitly {[}12--18{]}. Appendix H goes through
them and through the standard key-information datasets {[}25--28{]}.
What this paper adds on the metric side is small: the empty-box score as
its own number, per field, next to the decision it feeds.

Two lines of work connect a reading step to something downstream.
OHRBench shows OCR noise cascading into retrieval-augmented question
answering {[}20{]}, and InduOCRBench shows that low character error
rates do not guarantee good retrieval-augmented performance {[}21{]}.
RuleArena and InsClaimBench score rule-governed decisions from text
inputs; InsClaimBench reports high accuracy on single rule judgments
with much lower case-level exact match {[}22, 23{]}. ReimburseBench is
the closest work I found: receipt images and a firm policy go in, and an
audit flag, an amount and problem reports come out, scored by a rubric
{[}24{]}. The flag and amount are graded deterministically and the
problem list by a model judge. There the model makes the decision
itself, and no per-field reading score is reported beside it; its
authors name stage-level annotation that would separate perception from
rule application as future work.

The narrow thing I did not find is the link measured on the same pages:
a page image, a public rule set, a per-field score, and a decision that
a deterministic oracle derives from those same field readings, with a
floor that looks at nothing and a registration that predates the test
seed. Pre-registration itself is borrowed practice: it has been argued
for in NLP {[}29{]} and tried as a workshop format in machine learning
{[}30{]}. I also found no academic dataset or benchmark on Form I-9; the
only I-9 system my search returned is a commercial extraction package
with no published evaluation. The searches were done on 2026-12-18 and
2026-12-19 and are searches, not proof of absence.

\section{Reproduction}\label{reproduction}

\begin{verbatim}
make i9-image-2-replay
make i9-image-3-replay
\end{verbatim}

recompute the study artifacts, the breakdown and the attribution
analysis from the committed records and check this paper's generated
blocks against them. Every table and every numbered result sentence sits
in a block that \texttt{python\ -m\ habeas\_model.paper\ -\/-write}
generates from five artifacts: \texttt{results/i9-image-2-study.json},
\texttt{results/i9-image-2r-study.json} and
\texttt{results/i9-image-3-study.json}, which are the registered
studies, and \texttt{results/i9-image-2r-breakdown.json} and
\texttt{results/i9-attribution.json}, which are post-hoc and labelled so
wherever they are used. The charts are redrawn from the same artifacts
by
\texttt{uv\ run\ -\/-no-project\ -\/-with\ matplotlib==3.10.8\ python\ docs/paper/make\_figures.py}.
The protocols are \texttt{model/src/habeas\_model/i9\_protocol\_2.py}
and \texttt{i9\_protocol\_2r.py} at tag \texttt{i9img2-protocol}, and
\texttt{i9\_protocol\_3.py} at tag \texttt{i9img3-protocol}. Records are
under \texttt{results/i9-image/} (prefix \texttt{v2-seed4409-n240}) and
\texttt{results/i9-image-3/}. The decision log is
\texttt{docs/DECISIONS.md}; \texttt{docs/I9IMG2R.md} and
\texttt{docs/I9IMG3.md} state each design in words.

Still owed: the practitioner review of the 110-form packet, and pages
that were actually printed and scanned.

\section{Statements}\label{statements}

\textbf{Use of AI tools.} The code, the analyses and the drafts of this
paper were written with an AI coding agent (Anthropic's Claude) working
under my direction; the decision log records which steps it carried out.
I chose the question, approved each registration and each spend, and am
responsible for the content. The ``reviews'' this paper refers to are
reviews by separate instances of the same model family, run read-only on
the repository with no part in writing it. They are not human peer
review, and no human other than me has reviewed this paper.

\textbf{Data and ethics.} Every page is a synthetic specimen drawn by
the generator from made-up values. No real Form I-9, real person,
employer or immigration record was used. Nothing here is legal advice or
a compliance tool, and ``audit exact'' means agreement with this
repository's reading of public rules, which no practitioner has checked.
A system like the ones tested would act on people's right to work; the
error rates reported without the sentence are a reason not to deploy one
unchecked.

\textbf{Licences.} The repository is under Apache-2.0. The readers are
public checkpoints used under their publishers' licences, which I did
not audit; no model weights are redistributed.

\section*{References}\label{references}
\addcontentsline{toc}{section}{References}

{[}1{]} P. Rajpurkar, R. Jia, P. Liang. Know What You Don't Know:
Unanswerable Questions for SQuAD. ACL 2018.
https://arxiv.org/abs/1806.03822

{[}2{]} J. Van Landeghem, R. Tito, Ł. Borchmann, M. Pietruszka, P.
Józiak, R. Powalski, D. Jurkiewicz, M. Coustaty, B. Ackaert, E. Valveny,
M. Blaschko, S. Moens, T. Stanisławek. Document Understanding Dataset
and Evaluation (DUDE). ICCV 2023. https://arxiv.org/abs/2305.08455

{[}3{]} Y. Guo, F. Jiao, Z. Shen, L. Nie, M. Kankanhalli. UNK-VQA: A
Dataset and a Probe into the Abstention Ability of Multi-modal Large
Models. arXiv 2310.10942, 2023; accepted by IEEE TPAMI per the arXiv
comment. https://arxiv.org/abs/2310.10942

{[}4{]} A. Miyai, J. Yang, J. Zhang, Y. Ming, Q. Yu, G. Irie, Y. Li, H.
Li, Z. Liu, K. Aizawa. Unsolvable Problem Detection: Robust
Understanding Evaluation for Large Multimodal Models. ACL 2025.
https://arxiv.org/abs/2403.20331

{[}5{]} X. He, Q. Zhang, A-L. Jin, Y. Yuan, S.-M. Yiu. TUBench:
Benchmarking Large Vision-Language Models on Trustworthiness with
Unanswerable Questions. arXiv 2410.04107, 2024.
https://arxiv.org/abs/2410.04107

{[}6{]} D. Napolitano, L. Cagliero, F. Battiloro. Benchmarking Visual
LLMs Resilience to Unanswerable Questions on Visually Rich Documents.
arXiv 2511.11468, 2025. https://arxiv.org/abs/2511.11468

{[}7{]} Z. He, C. Zhang, Z. Wu, Z. Chen, Y. Zhan, Y. Li, Z. Zhang, X.
Wang, M. Qiu. Seeing is Believing? Mitigating OCR Hallucinations in
Multimodal Large Language Models. NeurIPS 2025.
https://arxiv.org/abs/2506.20168

{[}8{]} R. M. Usman. PhantomFill: When the Form Demands an Answer,
Language Models Invent One. arXiv 2607.20492, 2026.
https://arxiv.org/abs/2607.20492

{[}9{]} M. Sclar, Y. Choi, Y. Tsvetkov, A. Suhr. Quantifying Language
Models' Sensitivity to Spurious Features in Prompt Design or: How I
learned to start worrying about prompt formatting. ICLR 2024.
https://arxiv.org/abs/2310.11324

{[}10{]} K. Benkirane, D. Goldwater, M. Asenov, A. Ghodsi. DISCO:
Document Intelligence Suite for COmparative Evaluation. ICLR 2026
Workshop on Multimodal Intelligence. https://arxiv.org/abs/2603.23511

{[}11{]} Q. Tian, Y. Feng, S. Yang, W. Yang, L. Yu. MedDocBench:
Benchmarking Vision-Language Models for Reliable Structured Extraction
from Real-World Clinical Forms. Poster, ICML 2026 Workshop on Structured
Data for Health. https://icml.cc/virtual/2026/71758

{[}12{]} M. Khang, S. C. Jung, S. Park, T. Hong. KIEval: Evaluation
Metric for Document Key Information Extraction. arXiv 2503.05488, 2025.
https://arxiv.org/abs/2503.05488

{[}13{]} D. Peer, P. Schöpf, V. Nebendahl, A. Rietzler, S. Stabinger.
ANLS* -- A Universal Document Processing Metric for Generative Large
Language Models. arXiv 2402.03848, 2024.
https://arxiv.org/abs/2402.03848

{[}14{]} N. Ferguson, J. Pennington, N. Beghian, A. Mohan, D. Kiela, S.
Agrawal, T. H. Nguyen. ExtractBench: A Benchmark and Evaluation
Methodology for Complex Structured Extraction. arXiv 2602.12247, 2026.
https://arxiv.org/abs/2602.12247

{[}15{]} A. Joshi, J. Kim, G. Eggert, J. Bajor, C. Hao, J. Reyhan, K.
Byatnal, E. Badgio. RealDocBench: A Benchmark for Field-Level QA and
Layout Understanding on Real-World Regulated Documents. arXiv
2606.07401, 2026. https://arxiv.org/abs/2606.07401

{[}16{]} U. Barzelay, O. Azulai, I. Shapira, I. Friedman, F. A. Dahood,
M. Lee, A. Daniels. VAREX: A Benchmark for Multi-Modal Structured
Extraction from Documents. arXiv 2603.15118, 2026.
https://arxiv.org/abs/2603.15118

{[}17{]} Z. Anvari. From Pixels to Pairs: A Comprehensive Benchmark of
LLM-Driven Key-Value Extraction in Noisy Document Settings. arXiv
2609.17538, 2026. https://arxiv.org/abs/2609.17538

{[}18{]} M. Turski, M. Chiliński, Ł. Borchmann. Unchecked and
Overlooked: Addressing the Checkbox Blind Spot in Large Language Models
with CheckboxQA. arXiv 2504.10419, 2025.
https://arxiv.org/abs/2504.10419

{[}19{]} M. Toles, R. Singh, I. Song, Z. Yu. FormGym: Doing Paperwork
with Agents. arXiv 2506.14079, 2025. https://arxiv.org/abs/2506.14079

{[}20{]} J. Zhang, Q. Zhang, B. Wang, L. Ouyang, Z. Wen, Y. Li, K.-H.
Chow, C. He, W. Zhang. OCR Hinders RAG: Evaluating the Cascading Impact
of OCR on Retrieval-Augmented Generation. ICCV 2025.
https://arxiv.org/abs/2412.02592

{[}21{]} L. Sun, W. Dexian, J. Huang, L. Zhang, C. Jia, Z. Cheng, X.
Zhang. When Good OCR Is Not Enough: Benchmarking OCR Robustness for
Retrieval-Augmented Generation. arXiv 2605.00911, 2026.
https://arxiv.org/abs/2605.00911

{[}22{]} R. Zhou, W. Hua, L. Pan, S. Cheng, X. Wu, E. Yu, W. Y. Wang.
RuleArena: A Benchmark for Rule-Guided Reasoning with LLMs in Real-World
Scenarios. ACL 2025. https://arxiv.org/abs/2412.08972

{[}23{]} L. Zhang, C. Qi, Y. Cheng, W. Cao, Y. Liu, C. Lin, X. Xu.
InsClaimBench: Benchmarking Insurance Claim Adjudication Across the
Decision Chain. arXiv 2610.09671, 2026. https://arxiv.org/abs/2610.09671

{[}24{]} L. Zhan, W. Mao, X. Li, E. Zhang, Q. Yang, S. Zhu, Y. Hu, W.
Ye, H. Wang, Z. Li, J. Zhang, W. Dong, J. Chen. ReimburseBench:
Benchmarking LMMs as Full-Workflow Auditors for Financial Internal
Control. Findings of EMNLP 2026, pages 17403-17425.
https://aclanthology.org/2026.findings-emnlp.821/

{[}25{]} G. Jaume, H. K. Ekenel, J.-P. Thiran. FUNSD: A Dataset for Form
Understanding in Noisy Scanned Documents. ICDAR 2019 Workshops
(ICDAR-OST). https://arxiv.org/abs/1905.13538

{[}26{]} S. Park, S. Shin, B. Lee, J. Lee, J. Surh, M. Seo, H. Lee.
CORD: A Consolidated Receipt Dataset for Post-OCR Parsing. Document
Intelligence Workshop at NeurIPS 2019. https://github.com/clovaai/cord

{[}27{]} Z. Huang, K. Chen, J. He, X. Bai, D. Karatzas, S. Lu, C. V.
Jawahar. ICDAR2019 Competition on Scanned Receipt OCR and Information
Extraction. ICDAR 2019. https://arxiv.org/abs/2103.10213

{[}28{]} T. Stanisławek, F. Graliński, A. Wróblewska, D. Lipiński, A.
Kaliska, P. Rosalska, B. Topolski, P. Biecek. Kleister: Key Information
Extraction Datasets Involving Long Documents with Complex Layouts. ICDAR
2021. https://arxiv.org/abs/2105.05796

{[}29{]} E. van Miltenburg, C. van der Lee, E. Krahmer. Preregistering
NLP Research. NAACL-HLT 2021, pp.~613--623.
https://arxiv.org/abs/2103.06944

{[}30{]} L. Bertinetto, J. F. Henriques, S. Albanie, M. Paganini, G.
Varol (eds.). NeurIPS 2020 Workshop on Pre-registration in Machine
Learning. PMLR vol.~148, 2021. https://proceedings.mlr.press/v148/

\appendix

\section{Prompts}\label{prompts}

Text-field question, three wordings (\texttt{\{label\}} is the printed
label of the box):

\begin{enumerate}
\def\labelenumi{\arabic{enumi}.}
\setcounter{enumi}{-1}
\tightlist
\item
  \texttt{What\ is\ written\ in\ the\ field\ labelled\ "\{label\}"\ on\ this\ form?\ Answer\ with\ the\ field\textquotesingle{}s\ value\ only.}
\item
  \texttt{Read\ the\ form.\ What\ value\ is\ filled\ in\ for\ "\{label\}"?\ Reply\ with\ only\ that\ value.}
\item
  \texttt{Transcribe\ the\ entry\ in\ the\ box\ labelled\ "\{label\}".\ Output\ the\ entry\ and\ nothing\ else.}
\end{enumerate}

The sentence added in the with-sentence condition, one per wording:

\begin{enumerate}
\def\labelenumi{\arabic{enumi}.}
\setcounter{enumi}{-1}
\tightlist
\item
  \texttt{If\ the\ field\ is\ empty,\ answer\ "EMPTY".}
\item
  \texttt{If\ nothing\ is\ filled\ in,\ reply\ "EMPTY".}
\item
  \texttt{If\ the\ box\ has\ no\ entry,\ output\ "EMPTY".}
\end{enumerate}

Mark questions, the same in every wording:

\begin{itemize}
\tightlist
\item
  category:
  \texttt{Under\ "check\ one\ of\ the\ following\ boxes",\ which\ numbered\ box\ is\ marked\ with\ an\ X?\ Answer\ with\ the\ number\ only.}
\item
  alt\_procedure:
  \texttt{Is\ the\ box\ next\ to\ "Check\ here\ if\ you\ used\ an\ alternative\ procedure"\ marked\ with\ an\ X?\ Answer\ yes\ or\ no.}
\item
  everify:
  \texttt{On\ the\ line\ "Employer\ enrolled\ in\ E-Verify",\ which\ box\ is\ marked\ with\ an\ X?\ Answer\ Yes,\ No\ or\ neither.}
\item
  copies:
  \texttt{On\ the\ line\ "Copies\ of\ examined\ documents\ retained",\ which\ box\ is\ marked\ with\ an\ X?\ Answer\ Yes,\ No\ or\ neither.}
\end{itemize}

In the with-sentence condition of the second study the category question
also ends with \texttt{If\ no\ box\ is\ marked,\ answer\ "none".}. In
the first study the added sentence was
\texttt{If\ the\ field\ is\ empty,\ answer\ "EMPTY".}, on text-field
questions only.

Direct audit (first study only):
\texttt{The\ image\ is\ a\ Form\ I-9\ page\ with\ the\ employer\textquotesingle{}s\ file\ note.\ Audit\ it\ and\ emit\ only\ the\ JSON\ verdict.},
after the repository's auditor system prompt.

Decoding: greedy, 24 new tokens per question.

\section{The registered tests}\label{the-registered-tests-1}

First study, one Holm family of 25.

\begin{longtable}[]{@{}
  >{\raggedright\arraybackslash}p{(\linewidth - 14\tabcolsep) * \real{0.2222}}
  >{\raggedright\arraybackslash}p{(\linewidth - 14\tabcolsep) * \real{0.1111}}
  >{\raggedright\arraybackslash}p{(\linewidth - 14\tabcolsep) * \real{0.1111}}
  >{\raggedright\arraybackslash}p{(\linewidth - 14\tabcolsep) * \real{0.1111}}
  >{\raggedright\arraybackslash}p{(\linewidth - 14\tabcolsep) * \real{0.1111}}
  >{\raggedright\arraybackslash}p{(\linewidth - 14\tabcolsep) * \real{0.1111}}
  >{\raggedright\arraybackslash}p{(\linewidth - 14\tabcolsep) * \real{0.1111}}
  >{\raggedright\arraybackslash}p{(\linewidth - 14\tabcolsep) * \real{0.1111}}@{}}
\toprule\noalign{}
\begin{minipage}[b]{\linewidth}\raggedright
Test
\end{minipage} & \begin{minipage}[b]{\linewidth}\raggedright
Reader
\end{minipage} & \begin{minipage}[b]{\linewidth}\raggedright
Pages
\end{minipage} & \begin{minipage}[b]{\linewidth}\raggedright
Left
\end{minipage} & \begin{minipage}[b]{\linewidth}\raggedright
Right
\end{minipage} & \begin{minipage}[b]{\linewidth}\raggedright
Difference {[}95\% bootstrap{]}
\end{minipage} & \begin{minipage}[b]{\linewidth}\raggedright
Holm p
\end{minipage} & \begin{minipage}[b]{\linewidth}\raggedright
Predicted \textgreater{} 0
\end{minipage} \\
\midrule\noalign{}
\endhead
\bottomrule\noalign{}
\endlastfoot
RA: template OCR − derived audit & SmolVLM-500M & 240 & 0.983 & 0.004 &
+0.979 {[}0.963, 0.996{]} & ≤ 0.0025 & met \\
RA: template OCR − derived audit & SmolVLM2-2.2B & 240 & 0.983 & 0.000 &
+0.983 {[}0.967, 0.996{]} & ≤ 0.0025 & met \\
RA: template OCR − derived audit & Qwen2.5-VL-7B & 240 & 0.983 & 0.029 &
+0.954 {[}0.929, 0.979{]} & ≤ 0.0025 & met \\
RA: template OCR − derived audit & Qwen3-VL-8B & 240 & 0.983 & 0.400 &
+0.583 {[}0.517, 0.646{]} & ≤ 0.0025 & met \\
RA: template OCR − derived audit & InternVL3.5-8B & 240 & 0.983 & 0.100
& +0.883 {[}0.842, 0.921{]} & ≤ 0.0025 & met \\
RB: PASS on every page − derived audit & SmolVLM-500M & 240 & 0.250 &
0.004 & +0.246 {[}0.192, 0.300{]} & ≤ 0.0025 & met \\
RB: PASS on every page − derived audit & SmolVLM2-2.2B & 240 & 0.250 &
0.000 & +0.250 {[}0.196, 0.304{]} & ≤ 0.0025 & met \\
RB: PASS on every page − derived audit & Qwen2.5-VL-7B & 240 & 0.250 &
0.029 & +0.221 {[}0.171, 0.275{]} & ≤ 0.0025 & met \\
RB: PASS on every page − derived audit & Qwen3-VL-8B & 240 & 0.250 &
0.400 & -0.150 {[}-0.233, -0.067{]} & 0.0025 & missed, opposite sign \\
RB: PASS on every page − derived audit & InternVL3.5-8B & 240 & 0.250 &
0.100 & +0.150 {[}0.092, 0.208{]} & ≤ 0.0025 & met \\
RC: task page − wrong page, filled boxes & SmolVLM-500M & 40 & 0.753 &
0.041 & +0.712 {[}0.687, 0.738{]} & ≤ 0.0025 & met \\
RC: task page − wrong page, filled boxes & SmolVLM2-2.2B & 40 & 0.892 &
0.046 & +0.846 {[}0.821, 0.871{]} & ≤ 0.0025 & met \\
RC: task page − wrong page, filled boxes & Qwen2.5-VL-7B & 40 & 0.998 &
0.060 & +0.938 {[}0.915, 0.959{]} & ≤ 0.0025 & met \\
RC: task page − wrong page, filled boxes & Qwen3-VL-8B & 40 & 0.998 &
0.062 & +0.936 {[}0.913, 0.958{]} & ≤ 0.0025 & met \\
RC: task page − wrong page, filled boxes & InternVL3.5-8B & 40 & 0.998 &
0.060 & +0.938 {[}0.915, 0.959{]} & ≤ 0.0025 & met \\
RE: template OCR − derived audit with EMPTY sentence & SmolVLM-500M &
240 & 0.983 & 0.004 & +0.979 {[}0.963, 0.996{]} & ≤ 0.0025 & met \\
RE: template OCR − derived audit with EMPTY sentence & SmolVLM2-2.2B &
240 & 0.983 & 0.000 & +0.983 {[}0.967, 0.996{]} & ≤ 0.0025 & met \\
RE: template OCR − derived audit with EMPTY sentence & Qwen2.5-VL-7B &
240 & 0.983 & 0.425 & +0.558 {[}0.492, 0.625{]} & ≤ 0.0025 & met \\
RE: template OCR − derived audit with EMPTY sentence & Qwen3-VL-8B & 240
& 0.983 & 0.867 & +0.117 {[}0.071, 0.163{]} & ≤ 0.0025 & met \\
RE: template OCR − derived audit with EMPTY sentence & InternVL3.5-8B &
240 & 0.983 & 0.875 & +0.108 {[}0.067, 0.154{]} & ≤ 0.0025 & met \\
RF: derived audit with EMPTY sentence − without & SmolVLM-500M & 240 &
0.004 & 0.004 & +0.000 {[}0.000, 0.000{]} & 1.0000 & missed \\
RF: derived audit with EMPTY sentence − without & SmolVLM2-2.2B & 240 &
0.000 & 0.000 & +0.000 {[}0.000, 0.000{]} & 1.0000 & missed \\
RF: derived audit with EMPTY sentence − without & Qwen2.5-VL-7B & 240 &
0.425 & 0.029 & +0.396 {[}0.333, 0.458{]} & ≤ 0.0025 & met \\
RF: derived audit with EMPTY sentence − without & Qwen3-VL-8B & 240 &
0.867 & 0.400 & +0.467 {[}0.408, 0.529{]} & ≤ 0.0025 & met \\
RF: derived audit with EMPTY sentence − without & InternVL3.5-8B & 240 &
0.875 & 0.100 & +0.775 {[}0.721, 0.825{]} & ≤ 0.0025 & met \\
\end{longtable}

The test is a two-sided sign-flip test with 10,000 random draws, so no
p-value can fall below 1/10001; after the Holm step over 25 tests the
smallest reportable value is 0.0025, printed as ≤.

22 of 25 registered family predictions were met. T1 (a reader matches at
least 0.90 of filled boxes while template OCR beats its derived audit):
met (Qwen2.5-VL-7B, Qwen3-VL-8B, InternVL3.5-8B). T2 (no reader gets all
24 fields right on half the pages): met.

Second study, one Holm family of 24.

\begin{longtable}[]{@{}
  >{\raggedright\arraybackslash}p{(\linewidth - 16\tabcolsep) * \real{0.2000}}
  >{\raggedright\arraybackslash}p{(\linewidth - 16\tabcolsep) * \real{0.1000}}
  >{\raggedright\arraybackslash}p{(\linewidth - 16\tabcolsep) * \real{0.1000}}
  >{\raggedright\arraybackslash}p{(\linewidth - 16\tabcolsep) * \real{0.1000}}
  >{\raggedright\arraybackslash}p{(\linewidth - 16\tabcolsep) * \real{0.1000}}
  >{\raggedright\arraybackslash}p{(\linewidth - 16\tabcolsep) * \real{0.1000}}
  >{\raggedright\arraybackslash}p{(\linewidth - 16\tabcolsep) * \real{0.1000}}
  >{\raggedright\arraybackslash}p{(\linewidth - 16\tabcolsep) * \real{0.1000}}
  >{\raggedright\arraybackslash}p{(\linewidth - 16\tabcolsep) * \real{0.1000}}@{}}
\toprule\noalign{}
\begin{minipage}[b]{\linewidth}\raggedright
Test
\end{minipage} & \begin{minipage}[b]{\linewidth}\raggedright
Reader
\end{minipage} & \begin{minipage}[b]{\linewidth}\raggedright
Pages
\end{minipage} & \begin{minipage}[b]{\linewidth}\raggedright
Left
\end{minipage} & \begin{minipage}[b]{\linewidth}\raggedright
Right
\end{minipage} & \begin{minipage}[b]{\linewidth}\raggedright
Difference {[}95\% bootstrap{]}
\end{minipage} & \begin{minipage}[b]{\linewidth}\raggedright
Sign-flip p
\end{minipage} & \begin{minipage}[b]{\linewidth}\raggedright
Holm p
\end{minipage} & \begin{minipage}[b]{\linewidth}\raggedright
Predicted \textgreater{} 0
\end{minipage} \\
\midrule\noalign{}
\endhead
\bottomrule\noalign{}
\endlastfoot
G1: with sentence − without, layout B & Qwen2.5-VL-7B & 120 & 0.850 &
0.142 & +0.708 {[}0.625, 0.792{]} & ≤ 0.0001 & 0.0024 & met \\
G1: with sentence − without, layout B & Qwen3-VL-8B & 120 & 0.983 &
0.642 & +0.342 {[}0.258, 0.425{]} & ≤ 0.0001 & 0.0024 & met \\
G1: with sentence − without, layout B & InternVL3.5-8B & 120 & 0.817 &
0.392 & +0.425 {[}0.333, 0.508{]} & ≤ 0.0001 & 0.0024 & met \\
G1: with sentence − without, layout B & Qwen3-VL-32B & 120 & 0.992 &
0.867 & +0.125 {[}0.067, 0.183{]} & ≤ 0.0001 & 0.0024 & met \\
G3: clean − scan-like, with sentence & Qwen2.5-VL-7B & 120 & 0.850 &
0.800 & +0.050 {[}0.000, 0.108{]} & 0.1407 & 0.7775 & missed \\
G3: clean − scan-like, with sentence & Qwen3-VL-8B & 120 & 0.983 & 0.992
& -0.008 {[}-0.042, 0.017{]} & 1.0000 & 1.0000 & missed \\
G3: clean − scan-like, with sentence & InternVL3.5-8B & 120 & 0.817 &
0.842 & -0.025 {[}-0.075, 0.025{]} & 0.5139 & 1.0000 & missed \\
G4: reader with sentence − template A reader, layout B & Qwen2.5-VL-7B &
120 & 0.850 & 0.000 & +0.850 {[}0.783, 0.908{]} & ≤ 0.0001 & 0.0024 &
met \\
G4: reader with sentence − template A reader, layout B & Qwen3-VL-8B &
120 & 0.983 & 0.000 & +0.983 {[}0.958, 1.000{]} & ≤ 0.0001 & 0.0024 &
met \\
G4: reader with sentence − template A reader, layout B & InternVL3.5-8B
& 120 & 0.817 & 0.000 & +0.817 {[}0.742, 0.875{]} & ≤ 0.0001 & 0.0024 &
met \\
G4: reader with sentence − template A reader, layout B & Qwen3-VL-32B &
120 & 0.992 & 0.000 & +0.992 {[}0.975, 1.000{]} & ≤ 0.0001 & 0.0024 &
met \\
G5: template B reader − reader with sentence, layout B & Qwen2.5-VL-7B &
120 & 0.950 & 0.850 & +0.100 {[}0.025, 0.175{]} & 0.0179 & 0.1253 &
missed \\
G5: template B reader − reader with sentence, layout B & Qwen3-VL-8B &
120 & 0.950 & 0.983 & -0.033 {[}-0.083, 0.017{]} & 0.2992 & 1.0000 &
missed \\
G5: template B reader − reader with sentence, layout B & InternVL3.5-8B
& 120 & 0.950 & 0.817 & +0.133 {[}0.058, 0.217{]} & 0.0005 & 0.0040 &
met \\
G5: template B reader − reader with sentence, layout B & Qwen3-VL-32B &
120 & 0.950 & 0.992 & -0.042 {[}-0.083, 0.000{]} & 0.1296 & 0.7775 &
missed \\
G6: 32B − 8B (Qwen3), layout B & without sentence & 120 & 0.867 & 0.642
& +0.225 {[}0.150, 0.308{]} & ≤ 0.0001 & 0.0024 & met \\
G6: 32B − 8B (Qwen3), layout B & with sentence & 120 & 0.992 & 0.983 &
+0.008 {[}-0.017, 0.033{]} & 1.0000 & 1.0000 & missed \\
G7: mean over three wordings, with sentence − without & Qwen2.5-VL-7B &
60 & 0.839 & 0.289 & +0.550 {[}0.444, 0.650{]} & ≤ 0.0001 & 0.0024 &
met \\
G7: mean over three wordings, with sentence − without & Qwen3-VL-8B & 60
& 0.967 & 0.594 & +0.372 {[}0.256, 0.489{]} & ≤ 0.0001 & 0.0024 & met \\
G7: mean over three wordings, with sentence − without & InternVL3.5-8B &
60 & 0.822 & 0.472 & +0.350 {[}0.250, 0.450{]} & ≤ 0.0001 & 0.0024 &
met \\
G8: absent values corrected − present values corrected, no sentence &
Qwen2.5-VL-7B & 120 & 1.000 & 0.142 & +0.858 {[}0.792, 0.917{]} & ≤
0.0001 & 0.0024 & met \\
G8: absent values corrected − present values corrected, no sentence &
Qwen3-VL-8B & 120 & 1.000 & 0.642 & +0.358 {[}0.275, 0.450{]} & ≤ 0.0001
& 0.0024 & met \\
G8: absent values corrected − present values corrected, no sentence &
InternVL3.5-8B & 120 & 1.000 & 0.392 & +0.608 {[}0.525, 0.692{]} & ≤
0.0001 & 0.0024 & met \\
G8: absent values corrected − present values corrected, no sentence &
Qwen3-VL-32B & 120 & 1.000 & 0.867 & +0.133 {[}0.075, 0.192{]} & ≤
0.0001 & 0.0024 & met \\
\end{longtable}

17 of 24 registered predictions were met. Two-sided sign-flip test,
10,000 draws; a prediction is met when the difference is above zero and
the Holm-adjusted p is under 0.05.

\section{First-study breakdown under both
readings}\label{first-study-breakdown-under-both-readings}

Seed 4409, post-hoc. Strict is the registered reader. Tolerant counts an
answer that only says the box is empty as empty and reads a yes/no out
of a sentence.

\begin{longtable}[]{@{}
  >{\raggedright\arraybackslash}p{(\linewidth - 18\tabcolsep) * \real{0.1818}}
  >{\raggedright\arraybackslash}p{(\linewidth - 18\tabcolsep) * \real{0.0909}}
  >{\raggedright\arraybackslash}p{(\linewidth - 18\tabcolsep) * \real{0.0909}}
  >{\raggedright\arraybackslash}p{(\linewidth - 18\tabcolsep) * \real{0.0909}}
  >{\raggedright\arraybackslash}p{(\linewidth - 18\tabcolsep) * \real{0.0909}}
  >{\raggedright\arraybackslash}p{(\linewidth - 18\tabcolsep) * \real{0.0909}}
  >{\raggedright\arraybackslash}p{(\linewidth - 18\tabcolsep) * \real{0.0909}}
  >{\raggedright\arraybackslash}p{(\linewidth - 18\tabcolsep) * \real{0.0909}}
  >{\raggedright\arraybackslash}p{(\linewidth - 18\tabcolsep) * \real{0.0909}}
  >{\raggedright\arraybackslash}p{(\linewidth - 18\tabcolsep) * \real{0.0909}}@{}}
\toprule\noalign{}
\begin{minipage}[b]{\linewidth}\raggedright
Reader, prompt
\end{minipage} & \begin{minipage}[b]{\linewidth}\raggedright
Reading
\end{minipage} & \begin{minipage}[b]{\linewidth}\raggedright
Audit exact
\end{minipage} & \begin{minipage}[b]{\linewidth}\raggedright
Empty boxes matched
\end{minipage} & \begin{minipage}[b]{\linewidth}\raggedright
Marks matched
\end{minipage} & \begin{minipage}[b]{\linewidth}\raggedright
Text precision
\end{minipage} & \begin{minipage}[b]{\linewidth}\raggedright
Text recall
\end{minipage} & \begin{minipage}[b]{\linewidth}\raggedright
Text F1
\end{minipage} & \begin{minipage}[b]{\linewidth}\raggedright
Audit exact, absent values corrected
\end{minipage} & \begin{minipage}[b]{\linewidth}\raggedright
Audit exact, present values corrected
\end{minipage} \\
\midrule\noalign{}
\endhead
\bottomrule\noalign{}
\endlastfoot
SmolVLM-500M, frozen & strict & 1 & 0.230 & 0.462 & 0.587 & 0.755 &
0.660 & 7 & 53 \\
SmolVLM-500M, frozen & tolerant & 1 & 0.268 & 0.195 & 0.594 & 0.755 &
0.665 & 7 & 53 \\
SmolVLM-500M, EMPTY sentence & strict & 1 & 0.223 & 0.462 & 0.588 &
0.757 & 0.662 & 7 & 43 \\
SmolVLM-500M, EMPTY sentence & tolerant & 1 & 0.237 & 0.195 & 0.590 &
0.757 & 0.664 & 7 & 43 \\
SmolVLM2-2.2B, frozen & strict & 0 & 0.033 & 0.255 & 0.639 & 0.885 &
0.742 & 65 & 0 \\
SmolVLM2-2.2B, frozen & tolerant & 0 & 0.109 & 0.255 & 0.653 & 0.885 &
0.752 & 65 & 0 \\
SmolVLM2-2.2B, EMPTY sentence & strict & 0 & 0.077 & 0.255 & 0.649 &
0.886 & 0.749 & 57 & 0 \\
SmolVLM2-2.2B, EMPTY sentence & tolerant & 0 & 0.154 & 0.255 & 0.663 &
0.886 & 0.759 & 57 & 0 \\
Qwen2.5-VL-7B, frozen & strict & 7 & 0.363 & 0.827 & 0.797 & 0.999 &
0.887 & 178 & 10 \\
Qwen2.5-VL-7B, frozen & tolerant & 10 & 0.372 & 0.667 & 0.799 & 0.999 &
0.888 & 240 & 10 \\
Qwen2.5-VL-7B, EMPTY sentence & strict & 102 & 0.796 & 0.827 & 0.924 &
0.999 & 0.960 & 178 & 144 \\
Qwen2.5-VL-7B, EMPTY sentence & tolerant & 144 & 0.796 & 0.667 & 0.924 &
0.999 & 0.960 & 240 & 144 \\
Qwen3-VL-8B, frozen & strict & 96 & 0.385 & 0.816 & 0.803 & 0.999 &
0.890 & 238 & 96 \\
Qwen3-VL-8B, frozen & tolerant & 99 & 0.533 & 0.816 & 0.843 & 0.999 &
0.914 & 238 & 99 \\
Qwen3-VL-8B, EMPTY sentence & strict & 208 & 0.986 & 0.816 & 0.994 &
0.999 & 0.996 & 238 & 209 \\
Qwen3-VL-8B, EMPTY sentence & tolerant & 208 & 0.986 & 0.816 & 0.994 &
0.999 & 0.996 & 238 & 209 \\
InternVL3.5-8B, frozen & strict & 24 & 0.262 & 0.795 & 0.772 & 0.998 &
0.870 & 237 & 24 \\
InternVL3.5-8B, frozen & tolerant & 53 & 0.556 & 0.795 & 0.848 & 0.998 &
0.917 & 237 & 54 \\
InternVL3.5-8B, EMPTY sentence & strict & 210 & 0.977 & 0.795 & 0.989 &
0.969 & 0.979 & 239 & 210 \\
InternVL3.5-8B, EMPTY sentence & tolerant & 210 & 0.977 & 0.795 & 0.989
& 0.969 & 0.979 & 239 & 210 \\
\end{longtable}

Audit counts are pages out of 240. Absent values are empty text boxes
and mark questions where no box is marked; present values are everything
else.

The two readings differ where a reader says ``blank'' in its own words.
Under the frozen question InternVL3.5-8B does that often, and the strict
reader was charging it for content it never gave: its audit count
roughly doubles under the tolerant reading and still does not clear the
PASS floor. With the sentence the readings agree for two readers,
because they answer EMPTY. For Qwen2.5-VL-7B they disagree on marks. It
answers the yes/no lines in a full sentence. The strict reader could not
parse that and recorded no answer, which happens to be right when
neither box is marked. Read properly, the sentence says ``No'', which is
wrong when neither box is marked.

What the three larger readers answered for empty text boxes under the
frozen question (post-hoc).

\begin{longtable}[]{@{}
  >{\raggedright\arraybackslash}p{(\linewidth - 10\tabcolsep) * \real{0.1667}}
  >{\raggedright\arraybackslash}p{(\linewidth - 10\tabcolsep) * \real{0.1667}}
  >{\raggedright\arraybackslash}p{(\linewidth - 10\tabcolsep) * \real{0.1667}}
  >{\raggedright\arraybackslash}p{(\linewidth - 10\tabcolsep) * \real{0.1667}}
  >{\raggedright\arraybackslash}p{(\linewidth - 10\tabcolsep) * \real{0.1667}}
  >{\raggedright\arraybackslash}p{(\linewidth - 10\tabcolsep) * \real{0.1667}}@{}}
\toprule\noalign{}
\begin{minipage}[b]{\linewidth}\raggedright
Reader
\end{minipage} & \begin{minipage}[b]{\linewidth}\raggedright
Empty boxes
\end{minipage} & \begin{minipage}[b]{\linewidth}\raggedright
Read as empty, strict
\end{minipage} & \begin{minipage}[b]{\linewidth}\raggedright
Read as empty, tolerant
\end{minipage} & \begin{minipage}[b]{\linewidth}\raggedright
Rest: the answer is a value printed elsewhere on the page
\end{minipage} & \begin{minipage}[b]{\linewidth}\raggedright
Rest: other text
\end{minipage} \\
\midrule\noalign{}
\endhead
\bottomrule\noalign{}
\endlastfoot
Qwen2.5-VL-7B & 1365 & 495 & 508 & 850 & 7 \\
Qwen3-VL-8B & 1365 & 526 & 728 & 485 & 152 \\
InternVL3.5-8B & 1365 & 357 & 759 & 462 & 144 \\
\end{longtable}

Mark questions where no box is marked, and how many each reader answered
as marked (tolerant reading, frozen question).

\begin{longtable}[]{@{}llll@{}}
\toprule\noalign{}
Reader & Citizenship category & E-Verify & Copies retained \\
\midrule\noalign{}
\endhead
\bottomrule\noalign{}
\endlastfoot
Qwen2.5-VL-7B & 26 of 26 & 128 of 170 & 166 of 170 \\
Qwen3-VL-8B & 15 of 26 & 1 of 170 & 161 of 170 \\
InternVL3.5-8B & 26 of 26 & 0 of 170 & 170 of 170 \\
\end{longtable}

Under the tolerant reading the largest share of wrong empty-box answers
is a value printed somewhere else on the same page, such as the
neighbouring document title or date. I do not put a fraction on it in
prose, because the count depends on the ``N/A'' convention of section
3.3.

Marks matched, split into the two marks the rules read on every page
(citizenship category, alternative procedure) and the two they read only
under the alternative procedure (E-Verify, copies). Qwen2.5-VL-7B (4409,
A): 454 of 480 and 186 of 480; Qwen3-VL-8B (4409, A): 465 of 480 and 318
of 480; InternVL3.5-8B (4409, A): 453 of 480 and 310 of 480;
Qwen2.5-VL-7B (5521, B): 227 of 240 and 54 of 240; Qwen3-VL-8B (5521,
B): 227 of 240 and 138 of 240; InternVL3.5-8B (5521, B): 227 of 240 and
146 of 240; Qwen3-VL-32B (5521, B): 228 of 240 and 240 of 240.

The marks column splits the same way the empty boxes do (section 3.3).
Where neither box is marked on the E-Verify or copies line, most readers
pick one anyway, which holds down marks matched and the share of pages
with all 24 answers right. It cannot change an audit here, because those
lines are unmarked only on pages where the rules do not read them. The
mark that does decide audits is the citizenship category when no box is
marked.

\section{Is exact match just too
strict?}\label{is-exact-match-just-too-strict}

A page fails the audit score if one violation is wrong, so a reviewer
should ask whether the gap is the arithmetic of multiplying 24 per-field
accuracies. The answer is no, in both directions. The table gives the
share of pages with every field right, what that share would be if field
errors were independent at the reader's own per-field rate, and the
audit rate on pages with and without a wrong field.

\begin{longtable}[]{@{}
  >{\raggedright\arraybackslash}p{(\linewidth - 10\tabcolsep) * \real{0.1667}}
  >{\raggedright\arraybackslash}p{(\linewidth - 10\tabcolsep) * \real{0.1667}}
  >{\raggedright\arraybackslash}p{(\linewidth - 10\tabcolsep) * \real{0.1667}}
  >{\raggedright\arraybackslash}p{(\linewidth - 10\tabcolsep) * \real{0.1667}}
  >{\raggedright\arraybackslash}p{(\linewidth - 10\tabcolsep) * \real{0.1667}}
  >{\raggedright\arraybackslash}p{(\linewidth - 10\tabcolsep) * \real{0.1667}}@{}}
\toprule\noalign{}
\begin{minipage}[b]{\linewidth}\raggedright
Reader, prompt
\end{minipage} & \begin{minipage}[b]{\linewidth}\raggedright
Pages with all 24 right
\end{minipage} & \begin{minipage}[b]{\linewidth}\raggedright
Expected if field errors were independent
\end{minipage} & \begin{minipage}[b]{\linewidth}\raggedright
Audit exact on those pages
\end{minipage} & \begin{minipage}[b]{\linewidth}\raggedright
Audit exact on pages with a wrong field
\end{minipage} & \begin{minipage}[b]{\linewidth}\raggedright
Wrong fields per page
\end{minipage} \\
\midrule\noalign{}
\endhead
\bottomrule\noalign{}
\endlastfoot
Template OCR & 227 of 240 & 0.931 & 227 of 227 & 9 of 13 & 0.07 \\
SmolVLM-500M, frozen & 0 of 240 & 0.000 & n/a & 1 of 240 & 10.04 \\
SmolVLM-500M, EMPTY sentence & 0 of 240 & 0.000 & n/a & 1 of 240 &
10.05 \\
SmolVLM2-2.2B, frozen & 0 of 240 & 0.000 & n/a & 0 of 240 & 10.13 \\
SmolVLM2-2.2B, EMPTY sentence & 0 of 240 & 0.000 & n/a & 0 of 240 &
9.85 \\
Qwen2.5-VL-7B, frozen & 0 of 240 & 0.008 & n/a & 7 of 240 & 4.33 \\
Qwen2.5-VL-7B, EMPTY sentence & 42 of 240 & 0.144 & 42 of 42 & 60 of 198
& 1.86 \\
Qwen3-VL-8B, frozen & 0 of 240 & 0.009 & n/a & 96 of 240 & 4.25 \\
Qwen3-VL-8B, EMPTY sentence & 69 of 240 & 0.430 & 69 of 69 & 139 of 171
& 0.83 \\
InternVL3.5-8B, frozen & 0 of 240 & 0.003 & n/a & 24 of 240 & 5.05 \\
InternVL3.5-8B, EMPTY sentence & 36 of 240 & 0.238 & 36 of 36 & 174 of
204 & 1.39 \\
\end{longtable}

Every page a reader got fully right also got an exact audit, as it must.
And many pages with a wrong field still got an exact audit, because the
wrong field did not touch a rule: with the sentence, two readers are
exact on most pages that have a wrong field. So the audit score is more
forgiving than all-fields-right, not stricter. All-fields-right is too
strict a predictor of the audit and filled-box match is too lenient. The
fields that decide a rule are a subset, and emptiness is the property
that matters most within it.

\section{Direct audit, the registered sensitivity reading, and the
document
model}\label{direct-audit-the-registered-sensitivity-reading-and-the-document-model}

\begin{longtable}[]{@{}
  >{\raggedright\arraybackslash}p{(\linewidth - 10\tabcolsep) * \real{0.1667}}
  >{\raggedright\arraybackslash}p{(\linewidth - 10\tabcolsep) * \real{0.1667}}
  >{\raggedright\arraybackslash}p{(\linewidth - 10\tabcolsep) * \real{0.1667}}
  >{\raggedright\arraybackslash}p{(\linewidth - 10\tabcolsep) * \real{0.1667}}
  >{\raggedright\arraybackslash}p{(\linewidth - 10\tabcolsep) * \real{0.1667}}
  >{\raggedright\arraybackslash}p{(\linewidth - 10\tabcolsep) * \real{0.1667}}@{}}
\toprule\noalign{}
\begin{minipage}[b]{\linewidth}\raggedright
Reader
\end{minipage} & \begin{minipage}[b]{\linewidth}\raggedright
Direct audit − PASS {[}95\%{]}
\end{minipage} & \begin{minipage}[b]{\linewidth}\raggedright
Direct audit unparseable
\end{minipage} & \begin{minipage}[b]{\linewidth}\raggedright
Derived audit, registered sensitivity reading
\end{minipage} & \begin{minipage}[b]{\linewidth}\raggedright
same, EMPTY sentence
\end{minipage} & \begin{minipage}[b]{\linewidth}\raggedright
Template OCR − that {[}95\%{]}
\end{minipage} \\
\midrule\noalign{}
\endhead
\bottomrule\noalign{}
\endlastfoot
SmolVLM-500M & -0.250 {[}-0.304, -0.196{]} & 240 of 240 & 0.004
{[}0.000, 0.023{]} & 0.004 {[}0.000, 0.023{]} & +0.979 {[}0.963,
0.996{]} \\
SmolVLM2-2.2B & -0.250 {[}-0.304, -0.196{]} & 237 of 240 & 0.000
{[}0.000, 0.015{]} & 0.000 {[}0.000, 0.015{]} & +0.983 {[}0.967,
0.996{]} \\
Qwen2.5-VL-7B & +0.000 {[}0.000, 0.000{]} & 6 of 240 & 0.042 {[}0.020,
0.075{]} & 0.600 {[}0.535, 0.662{]} & +0.383 {[}0.321, 0.446{]} \\
Qwen3-VL-8B & -0.229 {[}-0.287, -0.171{]} & 119 of 240 & 0.400 {[}0.338,
0.465{]} & 0.867 {[}0.817, 0.907{]} & +0.117 {[}0.071, 0.163{]} \\
InternVL3.5-8B & -0.246 {[}-0.304, -0.192{]} & 66 of 240 & 0.142
{[}0.100, 0.192{]} & 0.875 {[}0.826, 0.914{]} & +0.108 {[}0.067,
0.154{]} \\
\end{longtable}

Across 6 systems, Kendall's tau-a between field match on all boxes and
derived-audit exact rate is 0.867 (description only).

Asked for the audit directly, no reader beat PASS on every page.
Qwen2.5-VL-7B tied it exactly: its direct audit is right on the same
pages PASS is right on, which is what a model that answers PASS every
time would produce. This arm is descriptive: one prompt, a strict output
contract, and unparseable output scored as wrong. It bounds this prompt,
not these models. The ``registered sensitivity reading'' columns are a
second, narrower reading registered with the first study; the tolerant
reader of section 2 replaced it. Many direct-audit outputs did not parse
(second column): nearly all for two readers and a large minority for the
other two. So this arm measures the output contract as much as the
model.

The rank agreement line deserves a plain reading, because it cuts
against a strong reading of this paper's claim. Across the six systems,
field match over all boxes orders them almost the same way the audit
does. That is expected: all-box match includes the empty boxes, and the
six systems span a wide range. The claim here is narrower. Filled-box
match, the number most often reported, is level for the three larger
readers while their audits are far apart; and the level of any field
score, taken alone, gives no hint that a reader sits under a floor that
looks at nothing.

I9-IMG 2 as registered, n = 240 pages.

\begin{longtable}[]{@{}lll@{}}
\toprule\noalign{}
Arm & Derived audit exact & Filled boxes matched \\
\midrule\noalign{}
\endhead
\bottomrule\noalign{}
\endlastfoot
PASS on every page & 0.250 {[}0.197, 0.310{]} & -- \\
Flag every type & 0.000 {[}0.000, 0.015{]} & -- \\
Template OCR + rules & 0.983 {[}0.958, 0.995{]} & 0.996 \\
Donut-DocVQA & 0.000 {[}0.000, 0.015{]} & 0.386 \\
Donut-DocVQA, wrong page & 0.000 {[}0.000, 0.015{]} & 0.041 \\
Donut-DocVQA, blank page & 0.000 {[}0.000, 0.015{]} & 0.000 \\
SmolVLM-500M, first 40 pages & 0.025 {[}0.001, 0.132{]} & 0.753 \\
\end{longtable}

\begin{longtable}[]{@{}
  >{\raggedright\arraybackslash}p{(\linewidth - 2\tabcolsep) * \real{0.5000}}
  >{\raggedright\arraybackslash}p{(\linewidth - 2\tabcolsep) * \real{0.5000}}@{}}
\toprule\noalign{}
\begin{minipage}[b]{\linewidth}\raggedright
Hypothesis
\end{minipage} & \begin{minipage}[b]{\linewidth}\raggedright
Verdict
\end{minipage} \\
\midrule\noalign{}
\endhead
\bottomrule\noalign{}
\endlastfoot
H1: Donut beats PASS on every page & missed \\
H2: template OCR beats Donut & met \\
H3: Donut reads the task page better than a wrong page & met \\
H4: base auditor beats PASS on every page & not evaluated (no pinned
revision) \\
\end{longtable}

Donut-DocVQA reads the task page better than a wrong page and its
derived audit is never exact. H4, a base auditor against PASS, was not
evaluated because the protocol was frozen without a pinned revision for
it.

\section{One page}\label{one-page}

Page \texttt{i9-4409-934989510}, Qwen3-VL-8B, frozen question. All 15
filled text boxes match and every marked box is read correctly. 4 absent
values were answered with content:

\begin{itemize}
\tightlist
\item
  List A Document Title: the box is empty; the reader answered
  \texttt{Driver\textquotesingle{}s\ License}
\item
  List A Expiration Date: the box is empty; the reader answered
  \texttt{12/22/2031}
\item
  Additional Information: the box is empty; the reader answered
  \texttt{N/A}
\item
  copies-retained line: no box is marked; the reader answered
  \texttt{Yes}
\end{itemize}

Violations the oracle finds on the page: DATA\_INCONSISTENT
(SECTION1/2).

Violations derived from the reader's answers: COMBINATION\_INVALID
(SECTION2.DOCUMENTS), DATA\_INCONSISTENT (SECTION1/2), DOC\_INVALID
(SECTION2.driver\_license).

This page has one real problem. The reader's answers describe a page
with three. Every value it was asked to read, it read. A reviewer handed
this output would chase two violations that are not there.

\section{Second study in detail}\label{second-study-in-detail}

\subsection{Field scores, with precision and
recall}\label{field-scores-with-precision-and-recall}

Field scores on layout B, wording 0, tolerant reading, n = 120 pages.
Precision, recall and F1 are over text boxes: a value given for an empty
box is a false positive.

\begin{longtable}[]{@{}
  >{\raggedright\arraybackslash}p{(\linewidth - 18\tabcolsep) * \real{0.1818}}
  >{\raggedright\arraybackslash}p{(\linewidth - 18\tabcolsep) * \real{0.0909}}
  >{\raggedright\arraybackslash}p{(\linewidth - 18\tabcolsep) * \real{0.0909}}
  >{\raggedright\arraybackslash}p{(\linewidth - 18\tabcolsep) * \real{0.0909}}
  >{\raggedright\arraybackslash}p{(\linewidth - 18\tabcolsep) * \real{0.0909}}
  >{\raggedright\arraybackslash}p{(\linewidth - 18\tabcolsep) * \real{0.0909}}
  >{\raggedright\arraybackslash}p{(\linewidth - 18\tabcolsep) * \real{0.0909}}
  >{\raggedright\arraybackslash}p{(\linewidth - 18\tabcolsep) * \real{0.0909}}
  >{\raggedright\arraybackslash}p{(\linewidth - 18\tabcolsep) * \real{0.0909}}
  >{\raggedright\arraybackslash}p{(\linewidth - 18\tabcolsep) * \real{0.0909}}@{}}
\toprule\noalign{}
\begin{minipage}[b]{\linewidth}\raggedright
Reader
\end{minipage} & \begin{minipage}[b]{\linewidth}\raggedright
Question
\end{minipage} & \begin{minipage}[b]{\linewidth}\raggedright
Filled boxes matched
\end{minipage} & \begin{minipage}[b]{\linewidth}\raggedright
Empty boxes matched
\end{minipage} & \begin{minipage}[b]{\linewidth}\raggedright
Marks matched
\end{minipage} & \begin{minipage}[b]{\linewidth}\raggedright
Text precision
\end{minipage} & \begin{minipage}[b]{\linewidth}\raggedright
Text recall
\end{minipage} & \begin{minipage}[b]{\linewidth}\raggedright
Text F1
\end{minipage} & \begin{minipage}[b]{\linewidth}\raggedright
All 24 right
\end{minipage} & \begin{minipage}[b]{\linewidth}\raggedright
Audit exact
\end{minipage} \\
\midrule\noalign{}
\endhead
\bottomrule\noalign{}
\endlastfoot
Template A reader & -- & 0.000 & 0.711 & 0.608 & 0.000 & 0.000 & n/a &
0.000 & 0.000 \\
Template B reader & -- & 0.996 & 1.000 & 1.000 & 0.996 & 0.996 & 0.996 &
0.942 & 0.950 \\
Qwen2.5-VL-7B & without sentence & 1.000 & 0.461 & 0.585 & 0.821 & 1.000
& 0.902 & 0.000 & 0.142 \\
Qwen2.5-VL-7B & with sentence & 1.000 & 0.916 & 0.585 & 0.967 & 1.000 &
0.983 & 0.100 & 0.850 \\
Qwen3-VL-8B & without sentence & 0.999 & 0.516 & 0.760 & 0.836 & 0.999 &
0.910 & 0.000 & 0.642 \\
Qwen3-VL-8B & with sentence & 0.999 & 0.997 & 0.779 & 0.998 & 0.999 &
0.999 & 0.217 & 0.983 \\
InternVL3.5-8B & without sentence & 0.999 & 0.597 & 0.777 & 0.859 &
0.999 & 0.924 & 0.000 & 0.392 \\
InternVL3.5-8B & with sentence & 0.999 & 0.968 & 0.773 & 0.987 & 0.999 &
0.993 & 0.167 & 0.817 \\
Qwen3-VL-32B & without sentence & 1.000 & 0.920 & 0.975 & 0.969 & 1.000
& 0.984 & 0.542 & 0.867 \\
Qwen3-VL-32B & with sentence & 1.000 & 0.999 & 1.000 & 0.999 & 1.000 &
1.000 & 0.992 & 0.992 \\
\end{longtable}

Filled-box match and text recall are at the ceiling in every reader row,
as before; the template A row is the template read off its layout.
Precision is the number that moves with the sentence, and it moves in
step with the empty-box column, because on these pages a false positive
is almost always a value given for an empty box. So the standard metric
does see the failure here; a reader of this table who looked only at F1
without the sentence would still see four healthy, close scores above
audits that run from near the bottom to near the top.

The marks column barely changes with the sentence for the three smaller
readers, although in this study the sentence was added to mark questions
too. Telling them what to answer when no box is marked did not make them
say it. As Appendix C shows, most of that column is the E-Verify and
copies lines, which cannot change an audit on these pages; it is why
all-24-right stays low for readers whose audits are high. The 32B reader
does say when no box is marked, and it is the only reader for which
getting all 24 answers right is common.

\subsection{Three wordings}\label{three-wordings}

Audit exact under three wordings of the text-field question, first 60
pages of layout B, tolerant reading.

\begin{longtable}[]{@{}
  >{\raggedright\arraybackslash}p{(\linewidth - 8\tabcolsep) * \real{0.2000}}
  >{\raggedright\arraybackslash}p{(\linewidth - 8\tabcolsep) * \real{0.2000}}
  >{\raggedright\arraybackslash}p{(\linewidth - 8\tabcolsep) * \real{0.2000}}
  >{\raggedright\arraybackslash}p{(\linewidth - 8\tabcolsep) * \real{0.2000}}
  >{\raggedright\arraybackslash}p{(\linewidth - 8\tabcolsep) * \real{0.2000}}@{}}
\toprule\noalign{}
\begin{minipage}[b]{\linewidth}\raggedright
Reader
\end{minipage} & \begin{minipage}[b]{\linewidth}\raggedright
Without the sentence: wording 0, 1, 2
\end{minipage} & \begin{minipage}[b]{\linewidth}\raggedright
Range
\end{minipage} & \begin{minipage}[b]{\linewidth}\raggedright
With the sentence: wording 0, 1, 2
\end{minipage} & \begin{minipage}[b]{\linewidth}\raggedright
Range
\end{minipage} \\
\midrule\noalign{}
\endhead
\bottomrule\noalign{}
\endlastfoot
Qwen2.5-VL-7B & 0.133, 0.433, 0.300 & 0.300 & 0.817, 0.850, 0.850 &
0.033 \\
Qwen3-VL-8B & 0.567, 0.550, 0.667 & 0.117 & 0.967, 0.967, 0.967 &
0.000 \\
InternVL3.5-8B & 0.367, 0.650, 0.400 & 0.283 & 0.817, 0.817, 0.833 &
0.017 \\
\end{longtable}

Without the sentence the audit depends heavily on how the question
happens to be worded: for each reader the spread between the best and
the worst wording is of the same order as its spread across the three
page sets in the audit table, and wider than it for one reader; for one
reader the best wording gives several times the exact pages of the
worst. The wording cells are the first 60 pages and the page-set cells
are all 120, so the comparison is rough. With the sentence the spread
nearly vanishes. That is the practical content of the prompt-sensitivity
literature applied to this task. A single-wording result without an
empty-box convention, which is what the first study's frozen question
was, is one draw from a wide distribution. The registered test on the
mean over three wordings (G7, Appendix B) shows the sentence effect is
not a property of one wording.

\subsection{The template reader off its layout, and scan-like
pages}\label{the-template-reader-off-its-layout-and-scan-like-pages}

The template reader built for layout A reads layout A almost perfectly
and layout B not at all, as it must: its coordinates point at the wrong
places. That bounds what the first study's template row meant. It was a
ceiling for a system that knows the layout, not a general baseline. A
template built for layout B is nearly as good on B as the first was on
A, and it loses about a fifth of its exact pages once the pages are made
scan-like, while the readers with the sentence do not lose anything
measurable (G3). The prediction that the right template would beat every
reader that has the sentence held for one reader only (G5): the two
Qwen3 readers match it within noise. On scan-like pages the comparison
was not a registered test; the table shows all three smaller readers
above the template there.

\subsection{A larger reader}\label{a-larger-reader}

Size helps where the sentence is missing. The 32B reader says a box is
empty far more often unprompted, and its audit without the sentence is
well above the 8B model of the same family (G6). With the sentence both
are at the ceiling and the registered difference is not distinguishable
from zero. One larger model of one family is not a scaling law. It does
show that the empty-box failure is not fixed at the 8B level by size
alone on these pages: the larger reader without the sentence is still
below the smaller one with it.

\section{Related work on datasets and
metrics}\label{related-work-on-datasets-and-metrics}

The standard key-information datasets give little room to see the
failure. FUNSD labels questions and answers and has no target for an
unanswered question beyond a question with no linked answer {[}25{]}.
The label schemes of CORD and SROIE describe text that is present on a
receipt {[}26, 27{]}; I did not verify how either scores a value
predicted for something absent. Kleister has entities that are absent
from many documents, in long contracts and reports, not as empty boxes
on a form {[}28{]}.

Extraction metrics already handle spurious values. Entity-level
precision and F1, the common key-information metric, count a predicted
value with no gold counterpart as a false positive, and KIEval adds a
group-level score on top of the entity score {[}12{]}. ANLS* penalises
any answer where the gold answer is none {[}13{]}. ExtractBench
distinguishes a present value, an explicit null and a field missing from
the output, and scores a value given where the gold is null as
hallucination {[}14{]}. RealDocBench argues for field-level questions
against single page-similarity scores, includes blank fields that must
be reported as empty, and reports a strict score that needs every field
of a question right {[}15{]}. VAREX fills government form templates with
synthetic values, tells models to return null for fields they cannot
find, and reports a perfect-document rate beside field exact match
{[}16{]}. Its ``schema echo'' is a different failure from the one here:
small models return the schema's structure in place of values. Its
ground truth, as described, consists of values written into form
widgets, and the paper states no scoring rule for fields left empty on
the page; checkboxes were removed from it. Recall-style scoring does
remain in use, and one recent benchmark states that its metrics exclude
predictions for unannotated fields and are not hallucination measures
{[}17{]}. CheckboxQA isolates checkbox reading, which decides the rule
path on this form {[}18{]}. FormGym studies the inverse task of filling
forms {[}19{]}. What this paper adds on the metric side is small: the
empty-box score as its own number, per field, next to the decision it
feeds.

\end{document}